\documentclass{article}
\PassOptionsToPackage{numbers,sort&compress}{natbib}
\usepackage[main,final]{neurips_2026}
\usepackage[T1]{fontenc}
\usepackage[utf8]{inputenc}
\usepackage{microtype}
\usepackage{amsmath,amssymb,amsfonts,amsthm,mathtools}
\usepackage{booktabs,tabularx,array}
\usepackage{graphicx,xcolor}
\usepackage{float}
\usepackage{nicefrac}
\usepackage{url}
\usepackage{hyperref}
\hypersetup{colorlinks=true,linkcolor=blue,citecolor=blue,urlcolor=blue,
  pdftitle={Label-Free Consistency Correction for Weak-to-Strong Generalization},
  pdfauthor={Qi He and Heng Huang}}
\usepackage[capitalize,noabbrev]{cleveref}
\crefname{appendix}{Appendix}{Appendices}
\Crefname{appendix}{Appendix}{Appendices}

\newtheorem{theorem}{Theorem}
\newtheorem{proposition}{Proposition}
\newtheorem{assumption}{Assumption}
\theoremstyle{definition}\newtheorem{definition}{Definition}

\newcommand{\E}{\mathbb E}
\newcommand{\R}{\mathbb R}
\newcommand{\cX}{\mathcal X}

\newcommand{\Risk}{\mathcal R}

\newcommand{\ip}[2]{\left\langle #1,#2\right\rangle}
\newcommand{\norm}[1]{\left\lVert #1\right\rVert}
\newcommand{\argmin}{\operatorname*{arg\,min}}
\newcommand{\argmax}{\operatorname*{arg\,max}}
\newcommand{\range}{\operatorname{range}}

\newcommand{\KL}{\operatorname{KL}}

\title{Label-Free Consistency Correction for Weak-to-Strong Generalization}
\author{%
  Qi He \\
  Department of Computer Science \\
  University of Maryland, College Park \\
  \texttt{qhe123@umd.edu}
  \And
  Heng Huang \\
  Department of Computer Science \\
  University of Maryland, College Park \\
  \texttt{heng@umd.edu}
}

\begin{document}
\maketitle
\begin{abstract}
Most explanations of weak-to-strong (W2S) generalization focus on why a strong student may fail to exactly imitate weak-label errors. We study a complementary mechanism: before student training, weak-teacher predictions may be inconsistent along semantic constraints specified independently of the weak model. When such constraints are valid for the target, these inconsistencies give label-free lower bounds on the risk reduction achievable by correcting weak labels, rather than merely indicating unstructured prediction error. We formalize this mechanism using Markov and Laplacian operators. Under exact target validity, Markov trajectory inconsistency equals the squared-risk gain from smoothing; under approximate validity, it remains a conservative lower bound after an explicit validity penalty. We then solve the associated minimax correction problem, obtaining a resolvent correction that continuously attenuates constraint-violating directions and reduces to the identity when validity uncertainty is too large. These results yield validity-adjusted correction (VAC), a split-sample pipeline that selects corrections from weak-teacher queries and predeclared validity budgets before training the strong student. On CIFAR-10, VAC certifies, with audited validity budgets, positive weak-label gains that hold against ground truth, while selecting by raw inconsistency picks an invalid constraint that increases the augmented teacher's risk; controlled graph-signal experiments confirm the predicted failure of hard projection, and on ARC, VAC selects and certifies an option-permutation correction without labels, and the corrected labels improve a stronger language-model student.
\end{abstract}

\section{Introduction}
Weak-to-strong (W2S) generalization asks whether a stronger student trained only on weak-model outputs can improve on its weak supervisor \citep{burns2024weak}. Much existing theory explains this phenomenon through the student: its capacity, representation, optimization dynamics, data overlap, or training objective may prevent exact imitation of the weak supervisor \citep{charikar2024quantifying,lang2024theoretical,shin2025data,xue2025representations,dong2025intrinsic,ildiz2025high,medvedev2025random,yao2025reverse}. This paper studies a complementary set of sufficient conditions. Rather than attempting to explain all W2S gains, we ask when weak supervision already contains an independently specified signal of its own errors before the strong student is trained.

The mechanism studied here is the following. Weak-teacher predictions can be inconsistent along constraints that are specified independently of the weak model. Examples include image transformations that should preserve class labels, paraphrases that should preserve meaning, and preference comparisons that should be consistent with an underlying utility. Such constraints are closely related to consistency regularization and augmentation invariance in semi-supervised learning \citep{laine2017temporal,tarvainen2017mean,miyato2019virtual,berthelot2019mixmatch,sohn2020fixmatch,chen2020group}, as well as utility-consistency structure in preference learning \citep{jiang2011hodge,ouyang2022training,rafailov2023dpo}. The key requirement is independent target validity: the constraint must be specified as a property of the target, not inferred from the weak teacher's behavior. If the weak teacher varies along a constraint where the target is known to vary little, that variation gives label-free evidence of weak-label error. If the target may vary substantially along the same constraint, the same weak-teacher variation may reflect target variation, so the lower bound must be reduced by an explicit validity budget.

The paper develops this mechanism in three steps. First, we fix a single semantic constraint and ask what can be inferred before student training. For reversible Markov constraints, the expected change in the weak teacher along a constraint trajectory is exactly the squared-risk gain from smoothing under exact target validity. Under approximate validity, the same quantity remains a conservative lower bound after subtracting a geometry-dependent penalty. This step turns trajectory inconsistency into a label-free lower bound on a correctable component of weak-label error.

Second, we ask how much correction is uniformly safe once a constraint-violating component has been identified. Hard projection is appropriate only under exact validity, because it can remove legitimate target variation when validity is approximate. A minimax analysis under a Laplacian validity budget instead yields a correction that attenuates constraint-violating directions while preserving directions that may contain target variation, and it reduces to the identity correction when no positive worst-case gain is possible.

Third, we turn the fixed-constraint lower bound into an operational W2S procedure, in the same broad training paradigm as distillation and pseudo-labeling but with a different source of label modification \citep{hinton2015distilling,xie2020noisy}. In applications, many candidate transformations, graphs, paraphrase generators, or filters may be available, and selecting the largest raw inconsistency can choose invalid constraints. We therefore use a lower-bound selection rule that chooses a candidate whose validity-adjusted gain is close to the best candidate's gain using only weak-teacher queries and validity budgets. We refer to the resulting selected-correction pipeline as validity-adjusted correction (VAC). A split-sample transfer bound then states when VAC yields an end-to-end W2S risk-improvement bound after student training, and a PAC-Bayes variant extends the same principle to large candidate families.

This paper makes three contributions. First, it identifies a label-free lower-bound formulation for weak-label error: weak-teacher trajectory inconsistency is an observable squared-risk gain under exact target validity and a conservative lower bound under approximate validity. Second, it solves the minimax correction problem under a Laplacian validity budget, yielding a resolvent correction when positive worst-case gain is possible and the identity map otherwise, with a stochastic-teacher extension that accounts for sampling variance. Third, it connects the correction lower bound to an end-to-end W2S workflow through ERM transfer, split-sample selection, PAC-Bayes candidate control, controlled graph-signal experiments, certified weak-label correction on CIFAR-10, and an ARC language-model experiment, each with invalid controls.

\section{Related work}
\paragraph{Weak-to-strong generalization.} The scalable-oversight formulation of W2S shows that stronger models trained on weak labels can outperform their weak supervisors \citep{burns2024weak}. Existing theory explains W2S gain through misfit on weak labels and extensions beyond squared loss \citep{charikar2024quantifying,mulgund2025misfit}, pseudolabel correction and coverage expansion \citep{lang2024theoretical}, and overlap density, a data property indicating points that contain both weak-accessible and strong-accessible patterns \citep{shin2025data}. Representation and intrinsic-dimension analyses explain W2S using discrepancies between weak and strong feature spaces \citep{xue2025representations,dong2025intrinsic}. High-dimensional and random-feature analyses characterize how model size, feature mismatch, and training dynamics affect W2S \citep{ildiz2025high,medvedev2025random}. Loss-level work studies reverse KL or reverse cross-entropy as alternatives to forward imitation \citep{yao2025reverse}. These theories primarily analyze conditions under which the student class, representation, data distribution, or objective prevents exact imitation of the weak supervisor. The present analysis is complementary to these explanations: it does not claim that all W2S gains arise from semantic inconsistency, but identifies conditions under which the weak teacher's own outputs contain an independently specified, label-free signal for correction before student training.

\paragraph{Distillation, self-training, and pseudo-labeling.} The W2S setting is related to knowledge distillation, where a student is trained to match a teacher's soft predictions \citep{hinton2015distilling}. It also resembles self-training and pseudo-labeling, where unlabeled examples receive model-generated targets that are later used for training; Noisy Student training is a prominent large-scale instance of this pattern \citep{xie2020noisy}. In these settings, performance depends on whether the student, augmentation procedure, or confidence filtering mitigates teacher noise. The present theory differs in the source of the label-modification signal. It does not require ground-truth labels, confidence calibration, or an already strong student; instead, independently valid semantic constraints make certain weak-teacher inconsistencies observable evidence for correcting weak labels.

Additional related work on consistency regularization, graph smoothing, inverse problems, and preference consistency is discussed in \Cref{app:related}.

\section{Setup and assumptions}
Let $(\cX,\mathcal B,P)$ be the input probability space, with sigma-field $\mathcal B$. On $L^2(P)$, write $\ip{f}{g}=\E_{X\sim P}[f(X)g(X)]$, $\norm{f}^2=\ip{f}{f}$, and let $I$ denote the identity operator. The target is $f^\star\in L^2(P)$, the weak teacher's mean prediction is $t\in L^2(P)$, and the population squared risk is
\begin{equation}
\Risk(h)=\norm{h-f^\star}_{L^2(P)}^2.
\end{equation}
A label-free semantic constraint is represented by a Markov kernel $K(x,dz)$ and its Markov operator
\begin{equation}
Tf(x)=\int f(z)K(x,dz).
\end{equation}
For a candidate family, denote by $K_a,T_a,\Lambda_a,$ and $\beta_a$ the corresponding kernel, Markov operator, semantic Laplacian, and validity budget; when a single candidate is fixed, the subscript is omitted. The kernel may be a random image transformation, a verified paraphrase transition, a retrieval-neighbor random walk, or an edge walk in a preference graph. The assumptions below separate three roles: how constraints are specified, how the induced averaging operator behaves, and how much target variation is allowed along the constraint. They do not assert that every proposed transformation is valid; rather, they specify when label-free inconsistency can be interpreted as evidence about weak-label error.

\begin{assumption}[Label-free constraint specification]\label{assump:pre}
There is an auxiliary sigma-field $\mathcal I$ that contains the information used to specify the constraints but does not contain target labels. The candidate index set $\mathcal A$, kernels $\{K_a:a\in\mathcal A\}$, nonnegative validity budgets $\{\beta_a:a\in\mathcal A\}$, and any prior $\pi\in\mathcal P(\mathcal A)$ are $\mathcal I$-measurable, where $\mathcal P(\mathcal A)$ denotes the set of probability distributions over $\mathcal A$. The weak-teacher statistics used later for estimation or selection are computed after this specification, and the validity inequalities in \cref{assump:valid} are not functions of the realized weak-teacher inconsistency statistics.
\end{assumption}

\begin{assumption}[Reversible positive Markov operator]\label{assump:rev}
For each $a\in\mathcal A$, $K_a$ has invariant measure $P$ and satisfies detailed balance,
\begin{equation}\label{eq:detailed_balance}
P(dx)K_a(x,dz)=P(dz)K_a(z,dx).
\end{equation}
Thus the associated operator $T_a$ is self-adjoint on $L^2(P)$. Assume $0\preceq T_a\preceq I$ in the Loewner order on self-adjoint operators; otherwise, if a reversible kernel has negative spectrum, all results are applied to its lazy version $(I+T_a)/2$.
\end{assumption}

\begin{assumption}[Target validity class]\label{assump:valid}
Let $\Lambda_a=I-T_a$. For each candidate $a$, the target satisfies
\begin{equation}\label{eq:validity_budget}
f^\star\in\mathcal F_{\beta_a}(\Lambda_a)
\quad\text{where}\quad
\mathcal F_{\beta_a}(\Lambda_a)
=\{f\in L^2(P):\norm{\Lambda_a^{1/2}f}\le\beta_a\}.
\end{equation}
Exact validity corresponds to $\beta_a=0$. If a data-dependent upper bound $\bar\beta_a$ is used, the bounds hold on the event
\begin{equation}\label{eq:validity_upper_event}
\mathcal E_\beta=\left\{\forall a\in\mathcal A:\norm{\Lambda_a^{1/2}f^\star}\le \bar\beta_a\right\},
\end{equation}
and the lower-bound and selection rules use $\bar\beta_a$ in place of $\beta_a$.
\end{assumption}

Together, these assumptions separate specification, analysis, and validity. Assumption~\ref{assump:pre} prevents post hoc constraint choice based on large weak-teacher variation; Assumption~\ref{assump:rev} makes $T_a$ a positive self-adjoint averaging operator on $L^2(P)$, which enables the spectral decomposition; and Assumption~\ref{assump:valid} bounds target variation along candidate $a$ through $\beta_a$. Thus $\beta_a=0$ gives exact invariance, larger $\beta_a$ yields more conservative bounds, and a candidate has a positive label-free lower bound only when this budget is independently specified or validated.

\paragraph{Sources of validity budgets.} Budgets may come from task structure, independent validity audits, or predeclared semantic priors. In the ARC experiment, option permutations and label styles give $\beta=0$ after a structural audit for position-referential questions, and the invalid control's budget $\beta=1$ follows from $\norm{f^\star}=1$. For the audited extension in \cref{eq:validity_upper_event}, the deployed transformation is frozen before a teacher-blind calibration sample is used to bound target variation. For a binary target $f^\star\in\{0,1\}$, $\norm{\Lambda_a^{1/2}f^\star}^2=\frac12\Pr_{X\sim P,\,Z\sim K_a(X,\cdot)}[f^\star(X)\ne f^\star(Z)]$, so a simultaneous upper bound $\bar q_a$ on this class-change probability yields $\bar\beta_a=\sqrt{\bar q_a/2}$, or $\sqrt{\bar q_a/4}$ for the lazy kernel. When this audit uses gold labels, correction is label-free conditional on that independent calibration set. The CIFAR graph budgets are obtained by such an audit (\Cref{sec:cifar}).

\begin{definition}[Validity-adjusted correction]\label{def:vac}
Given a predeclared candidate family $\mathcal A$ and validity budgets $\{\beta_a:a\in\mathcal A\}$, the validity-adjusted correction (VAC) procedure selects and applies a weak-label correction using weak-teacher queries and the predeclared validity information. On an independent scoring sample, it evaluates each candidate correction $h_a$ and computes a conservative score $\mathcal L_a$ for its validity-adjusted gain, then selects $\widehat a\in\argmax_{a\in\mathcal A}\mathcal L_a$. For the end-to-end transfer guarantee, the selected correction $h_{\widehat a}$ is applied to a disjoint weak-labeled training sample, and the strong student is trained on these corrected weak labels.
\end{definition}

\section{Theory: from lower bounds to minimax correction}
Following the sequence introduced above, this section first studies a fixed predeclared constraint, then optimizes the correction under approximate validity, and finally controls data-dependent selection and student training. Complete proofs are in the appendix.

\subsection{Markov lower bounds and student transfer}
The first stage fixes a semantic constraint and asks what weak-teacher queries imply about risk reduction. Fix an integer $k\ge1$. Let $X_0\sim P$ and, conditional on $X_r$, draw $X_{r+1}\sim K(X_r,\cdot)$ for $r=0,\ldots,2k-1$. Under \cref{assump:rev}, this gives a stationary reversible Markov chain $(X_0,\ldots,X_{2k})$ with transition operator $T$. Define the trajectory inconsistency
\begin{equation}\label{eq:Ck}
C_k(t)=\ip{t}{(I-T^{2k})t}=\frac12\E\bigl(t(X_0)-t(X_{2k})\bigr)^2.
\end{equation}
This quantity is the expected squared change in the weak teacher after moving along the semantic chain. It is observable because it uses only weak-teacher evaluations on constraint-related inputs. If the target is invariant along the chain, meaning that $T f^\star=f^\star$, then any variation of the weak teacher along this chain cannot be attributed to target variation and therefore identifies a component of weak-label error.
To quantify the penalty for approximate validity, also define
\begin{equation}\label{eq:Ak}
A_k(t)=\norm{\Lambda^{1/2}\textstyle\sum_{r=0}^{k-1}T^rt}=\norm{(\Lambda^\dagger)^{1/2}(I-T^k)t},
\end{equation}
where $\Lambda^\dagger$ is the Moore--Penrose inverse of $\Lambda$; the first expression is finite even when $\Lambda^\dagger$ is unbounded, because $(I-T^k)t=\Lambda\sum_{r<k}T^rt$.
The factor $A_k(t)$ measures the sensitivity of this correction to target variation allowed by the validity budget; it is the term that converts exact invariance into approximate invariance.

\begin{theorem}[Markov smoothing risk identity]\label{thm:markov}
Suppose \cref{assump:rev} holds, $t\in L^2(P)$, and $\tilde t_k=T^kt$. Then the population gain from Markov smoothing is
\begin{equation}\label{eq:markov_master}
\Risk(t)-\Risk(\tilde t_k)=C_k(t)-2\ip{(I-T^k)t}{f^\star}.
\end{equation}
Consequently, exact validity $\Lambda f^\star=0$ gives
\begin{equation}\label{eq:exact_markov}
\Risk(t)-\Risk(\tilde t_k)=C_k(t),
\end{equation}
while approximate validity $\norm{\Lambda^{1/2}f^\star}\le\beta$ gives
\begin{equation}\label{eq:approx_markov}
\Risk(t)-\Risk(\tilde t_k)\ge C_k(t)-2\beta A_k(t)\ge C_k(t)-2\beta\sqrt{kC_k(t)}.
\end{equation}
\end{theorem}
The proof of \Cref{thm:markov} is given in \Cref{app:markov}.
The theorem should be read as a decomposition of the correction gain into an observable term and a target-validity term. Exact validity removes the second term, so trajectory inconsistency equals squared-risk improvement. Approximate validity does not give equality, but it bounds the unobserved target-validity term by $2\beta A_k(t)$.

The trajectory inconsistency can be estimated without ground-truth labels. If $|t|\le B$ and
$\widehat C_k=\frac1{2N}\sum_{i=1}^N(t(X_0^{(i)})-t(X_{2k}^{(i)}))^2$
is computed from $N$ independent stationary trajectories, then for $\alpha\in(0,1)$, with probability at least $1-\alpha$,
\begin{equation}\label{eq:finite_query_bound}
C_k(t)\ge \widehat C_k-2B^2\sqrt{\frac{\log(1/\alpha)}{2N}}.
\end{equation}

The next proposition makes explicit when such a population correction lower bound transfers to a trained student. It applies to Markov smoothing with $\bar t=\tilde t_k$, and also to any later selected correction whose conditional mean is fixed before the student-training sample is drawn.

\begin{proposition}[Transfer radius]
\label{prop:student_transfer}
Let $\bar t$ be a corrected weak-label mean that is fixed before the student-training
sample is drawn, or is selected on an independent split. Define its population correction
gain
\[
G_{\bar t}:=\Risk(t)-\Risk(\bar t)
=
\|t-f^\star\|^2-\|\bar t-f^\star\|^2 .
\]
For any student predictor $\widehat h$, the exact transfer identity is
\[
\Risk(t)-\Risk(\widehat h)
=
G_{\bar t}
-
2\langle \bar t-f^\star,\widehat h-\bar t\rangle
-
\|\widehat h-\bar t\|^2 .
\]
Consequently, if the label-free lower-bound step gives $G_{\bar t}\ge \Gamma$ and
$\|\widehat h-\bar t\|\le \Delta$, then
\[
\Risk(t)-\Risk(\widehat h)
\ge
\Gamma-2M\Delta-\Delta^2,
\qquad
M:=\|\bar t-f^\star\|.
\]
If $\Gamma>0$, the trained student has smaller risk than the weak teacher whenever
\[
\Delta < \tau(\Gamma,M)
:=
\sqrt{M^2+\Gamma}-M .
\]
\end{proposition}

\Cref{app:student_transfer} proves \Cref{prop:student_transfer} and decomposes the radius $\Delta$ into approximation, estimation, and optimization terms for approximate empirical risk minimization (ERM); a high-probability bound on the estimation term requires a uniform-convergence argument for the student class, which we do not state. The proposition shows that a population lower bound is not
automatically inherited by the trained student. The population correction supplies a
lower-bound margin $\Gamma$, while student training subtracts a sharp
radius penalty. The critical radius
$\tau(\Gamma,M)$
is the largest $L^2(P)$ distance from the corrected label that can be tolerated
under worst-case alignment of the student error. Thus a small lower-bound margin
requires accurate imitation of the corrected labels, whereas a larger margin can
tolerate larger approximation, estimation, or optimization error.

\Cref{thm:markov} and \Cref{prop:student_transfer} separate the two parts of the W2S argument. The first result gives a population lower bound for a corrected weak label, while the second result states when a student trained on that correction inherits the gain. This separation also explains why a positive label-free lower bound is not by itself sufficient: it must be larger than the approximation, estimation, and optimization errors incurred when learning the corrected labels.

\subsection{The minimax correction problem}
The lower-bound stage identifies when correction can improve the weak teacher, but it does not determine the correction magnitude. Hard projection removes every component outside the constraint subspace and is optimal when $\beta=0$, but under approximate validity those directions may contain legitimate target variation. The next stage therefore chooses the corrected label by maximizing its worst-case gain over all targets satisfying the validity budget.

We now work in a finite-dimensional Hilbert space $\mathcal H$, with its inner product and norm. Fix $t\in\mathcal H$ and a self-adjoint $\Lambda\succeq0$. For $\beta\ge0$, define the validity class
\begin{equation}\label{eq:Fbeta}
\mathcal F_\beta(\Lambda)=\{f\in\mathcal H:\norm{\Lambda^{1/2}f}\le \beta\}.
\end{equation}
For any corrected label vector $h\in\mathcal H$, define its worst-case gain over the teacher $t$ by
\begin{equation}\label{eq:Psi_def}
\Psi_\Lambda(h;t,\beta)=\inf_{f\in\mathcal F_\beta(\Lambda)}\{\norm{t-f}^2-\norm{h-f}^2\}.
\end{equation}
A positive value is equivalent to $h$ having smaller squared risk than the teacher uniformly over all targets satisfying the validity budget.

Let $\Pi_0$ be the orthogonal projection onto $\ker(\Lambda)$ and $\Pi_+=I-\Pi_0$. Let $\Lambda^\dagger$ denote the Moore--Penrose inverse of $\Lambda$. Choose an orthonormal eigenbasis $\{u_j\}$ of $\Pi_+\mathcal H$, with $\Lambda u_j=\lambda_j u_j$, $\lambda_j>0$, and write $v_j=\ip{v}{u_j}$ for spectral coordinates. Then $(\Lambda^\dagger)^{1/2}u_j=\lambda_j^{-1/2}u_j$, and $(\Lambda^\dagger)^{1/2}$ vanishes on $\ker(\Lambda)$.

\begin{theorem}[Sharp minimax correction under Laplacian validity]\label{thm:sharp_minimax}
Assume $0<\beta<\norm{\Lambda^{1/2}t}$. Then the unique maximizer of $\sup_{h\in\mathcal H}\Psi_\Lambda(h;t,\beta)$ is the resolvent smoother
\begin{equation}\label{eq:hstar}
h^\star=\Pi_0t+\theta(\Lambda+\theta I)^{-1}\Pi_+t,
\end{equation}
where $\theta>0$ is the unique solution of
\begin{equation}\label{eq:theta_full}
\beta^2=\theta^2\sum_{\lambda_j>0}\frac{\lambda_j t_j^2}{(\lambda_j+\theta)^2}.
\end{equation}
The optimal worst-case gain is
\begin{equation}\label{eq:sharp_gain}
\Psi_\Lambda(h^\star;t,\beta)=\sum_{\lambda_j>0}\left(\frac{\lambda_j}{\lambda_j+\theta}\right)^2t_j^2,
\end{equation}
and this value is attained in the minimax problem: for every correction $h$ with finite worst-case gain, some $f_h\in\mathcal F_\beta(\Lambda)$ attains the infimum in \eqref{eq:Psi_def}. Since $h^\star$ maximizes $\Psi_\Lambda(\cdot;t,\beta)$, no rule depending only on $(t,\Lambda,\beta)$ has a uniformly larger worst-case gain. Moreover, $(h^\star,h^\star)$ is a saddle point: $h^\star$ is the Euclidean projection of $t$ onto $\mathcal F_\beta(\Lambda)$, the target $f=h^\star$ is least favorable for $h^\star$, and the min--max value $\inf_{f\in\mathcal F_\beta(\Lambda)}\sup_h\{\norm{t-f}^2-\norm{h-f}^2\}=\inf_{f\in\mathcal F_\beta(\Lambda)}\norm{t-f}^2$ equals \eqref{eq:sharp_gain}.
\end{theorem}
The proof of \Cref{thm:sharp_minimax} is given in \Cref{app:minimax}.
The theorem formalizes why approximate validity leads to continuous attenuation rather than hard projection. Directions with large semantic variation are attenuated, but directions in which the target may vary are not forced to zero. When the validity budget is large enough to explain the teacher's inconsistency, the identity correction is minimax, as the first boundary case below shows.

Two boundary cases and two auxiliary consequences clarify the theorem. If $\beta\ge\norm{\Lambda^{1/2}t}$, the optimal value is zero and is achieved by $h=t$, so no nontrivial correction has positive worst-case gain. If $\beta=0$, hard projection $h^\star=\Pi_0t$ is the exact maximizer, with gain $\norm{\Pi_+t}^2$. Moreover, any correction with finite worst-case gain must preserve the unconstrained component $\Pi_0t$; changing it makes $\Psi_\Lambda(h;t,\beta)=-\infty$, because $\mathcal F_\beta(\Lambda)$ imposes no restriction on $\ker(\Lambda)$. Finally, the proof yields the fixed-correction formula
\begin{equation}\label{eq:fixed_correction_formula}
\Psi_\Lambda(h;t,\beta)=2\ip{t}{c}-\norm{c}^2-2\beta\norm{(\Lambda^\dagger)^{1/2}c},\qquad c=t-h,\quad c\perp\ker(\Lambda).
\end{equation}
For hard projection $h_{\rm HP}=\Pi_0t$, this becomes
\begin{equation}\label{eq:hard_projection_gain}
\Psi_\Lambda(h_{\rm HP};t,\beta)=\norm{\Pi_+t}^2-2\beta\norm{(\Lambda^\dagger)^{1/2}\Pi_+t}.
\end{equation}
Thus hard projection has negative worst-case gain whenever the right-hand side is negative.

The deterministic minimax theorem treats the weak teacher as its mean prediction. When the weak supervisor is stochastic, as in LLM sampling or weak-judge evaluations, correction must also account for teacher sampling variance. The following spectral extension keeps the same validity-budget logic while adding the variance contribution of each semantic eigendirection.

\begin{proposition}[Stochastic-teacher minimax spectral correction]\label{prop:stochastic_teacher}
Work on the positive semantic subspace, with a fixed orthonormal eigenbasis $\Lambda u_j=\lambda_j u_j$, $\lambda_j>0$. Let the weak teacher output $Y=t+\zeta$ with $\E\zeta=0$ and arbitrary covariance $\Sigma$. For a spectral smoother $S_su_j=s_ju_j$, $s_j\in[0,1]$, define $\nu_j=\ip{u_j}{\Sigma u_j}$, $a_j=t_j^2+\nu_j$, and $J=\{j:t_j\ne0\}$. The worst-case expected gain is
\begin{equation}\label{eq:stoch_gain_main}
\Gamma_\Sigma(s)=\sum_{\lambda_j>0}(1-s_j^2)(t_j^2+\nu_j)
-2\beta\left(\sum_{\lambda_j>0}\frac{(1-s_j)^2t_j^2}{\lambda_j}\right)^{1/2}.
\end{equation}
For pure-noise modes with $t_j=0$ and $\nu_j>0$, every maximizer sets $s_j^\star=0$. On the mean-carrying modes, define
\[
\beta_c^2=\sum_{j\in J}\frac{\lambda_j a_j^2}{t_j^2}.
\]
If $\beta=0$, then $s_j^\star=0$ for all $j\in J$. If $0<\beta<\beta_c$, the unique maximizer is interior and has
\begin{equation}\label{eq:stoch_filter_main}
s_j^\star=\frac{t_j^2}{t_j^2+\eta\lambda_j(t_j^2+\nu_j)},
\qquad
\beta^2=\sum_{j\in J}\frac{\lambda_jt_j^2(t_j^2+\nu_j)^2}{[t_j^2+\eta\lambda_j(t_j^2+\nu_j)]^2},
\end{equation}
for the unique $\eta>0$ solving the displayed equation. If $\beta\ge\beta_c$, then $s_j^\star=1$ for all $j\in J$, so no mean-carrying component is corrected. Coordinates with $t_j=\nu_j=0$ do not affect the objective, and setting $\nu_j=0$ recovers the deterministic resolvent filter after reparametrizing $\eta=1/\theta$.
\end{proposition}
The proof of \Cref{prop:stochastic_teacher} is given in \Cref{app:stochastic}.
This result identifies the optimal diagonal spectral smoother under approximate semantic validity, among smoothers that preserve the nullspace component. The filter depends on the teacher's mean and variance spectra $t_j^2$ and $\nu_j$, which are known or estimated from independent teacher queries, and it is applied to a fresh noisy teacher output $Y$. The deterministic solution is the resolvent filter $S_\theta=\theta(\Lambda+\theta I)^{-1}$: directions with larger Laplacian eigenvalues receive stronger attenuation, whereas low-eigenvalue directions that may contain target variation are preserved. The stochastic extension implies that high teacher sampling variance also favors attenuation, while a sufficiently large validity budget makes the identity map optimal on mean-carrying modes. For spectral smoothers, the covariance $\Sigma$ need not commute with $\Lambda$; only the diagonal spectral variances $\nu_j=\ip{u_j}{\Sigma u_j}$ enter the trace term. The hard-projection formula identifies the corresponding failure condition: if target-validity uncertainty is large relative to the teacher's constraint-violating energy, exact projection can increase worst-case risk.

\subsection{Finite-query selection of constraints and filters}
The final stage removes the assumption that the correction is fixed in advance. In applications, the constraint is often selected from a finite or parameterized family of transformation sets, paraphrase generators, graph builders, or smoothing parameters. Maximizing unadjusted inconsistency does not yield a valid lower bound, because a class-changing transformation can produce high inconsistency without implying weak-label error. The selection rule must therefore use a lower confidence bound on validity-adjusted gain.

Let $\mathcal A$ be a finite set of candidates. Candidate $a$ specifies $(\Lambda_a,h_a,\beta_a)$, where $h_a$ is the corrected weak label and $\beta_a$ is a validity budget. Require $c_a=t-h_a\in\range(\Lambda_a)$, so the correction preserves the teacher's nullspace component, and define
\begin{equation}\label{eq:HD}
H_a=2\ip{t}{c_a}-\norm{c_a}^2=\norm{t}^2-\norm{h_a}^2,
\qquad
D_a=\norm{(\Lambda_a^\dagger)^{1/2}c_a}^2.
\end{equation}
The term $H_a$ is the observable quadratic gain associated with replacing $t$ by $h_a$, while $D_a$ measures the exposure of the removed component to target variation allowed by the semantic constraint. Their combination gives the validity-adjusted lower bound $\Gamma_a=H_a-2\beta_a\sqrt{D_a}$.

\begin{theorem}[Conservative finite-query selection]\label{thm:selection}
Let $S_a=\sqrt{D_a}$, so that $\Gamma_a=H_a-2\beta_aS_a$, and fix $\delta\in(0,1)$. Suppose that, with probability at least $1-\delta$, the scoring sample gives numbers $\underline H_a,\overline S_a$ satisfying, simultaneously for all $a\in\mathcal A$,
\begin{equation}\label{eq:score_conf_event}
H_a-\varepsilon_H\le \underline H_a\le H_a,
\qquad
S_a\le \overline S_a\le S_a+\varepsilon_S .
\end{equation}
Let $\beta_a$ be a valid budget, $f^\star\in\mathcal F_{\beta_a}(\Lambda_a)$, and let $\bar\beta_a$ be the budget used by the selection rule, with
$\beta_a\le\bar\beta_a\le\beta_a+\varepsilon_\beta$ on the same event, and choose
\begin{equation}\label{eq:lower_confidence_stat}
\widehat a\in\argmax_{a\in\mathcal A}\mathcal L_a,
\qquad
\mathcal L_a=\underline H_a-2\bar\beta_a\overline S_a .
\end{equation}
Then, on this event, every score is conservative, $\mathcal L_a\le\Gamma_a$, and if $S_a\le S_{\max}$ for all $a$,
\begin{equation}\label{eq:oracle_beta}
\Gamma_{\widehat a}
\ge
\max_{a\in\mathcal A}\Gamma_a
-
\bigl(\varepsilon_H+2\bar\beta_{\max}\varepsilon_S+2\varepsilon_\beta S_{\max}\bigr),
\qquad
\bar\beta_{\max}=\max_a\bar\beta_a .
\end{equation}
For exact budgets, $\varepsilon_\beta=0$.
\end{theorem}
The proof of \Cref{thm:selection} is given in \Cref{app:selection}. The theorem is stated at the level of conservative scores: any finite-candidate construction that lower-bounds $H_a$ and upper-bounds $S_a$ can be used for selection. A bounded empirical instantiation based on Hoeffding inequalities is given in \Cref{app:selection}. In the CIFAR experiment, the scores are computed exactly on a finite pool, so the rule applies with $\varepsilon_H=\varepsilon_S=0$ and only the budgets are estimated; the synthetic selection study instead perturbs population scores with simulated Gaussian estimation noise (\Cref{app:expdetails}).

In the terminology of \Cref{def:vac}, \Cref{thm:selection} justifies the scoring stage of VAC: the selected score remains conservative after data-dependent candidate selection, and its population lower-bound value is close to the best validity-adjusted value in the candidate family.

The finite-query result controls the correction selected from weak-teacher queries, but student training introduces a second source of randomness. The next proposition states the independence conditions under which the selected population lower bound can be combined with the ERM transfer result.

\begin{proposition}[Split-sample selected-correction transfer]\label{prop:split_transfer}
Let $D_{\rm build},D_{\rm score},D_{\rm train}$ be mutually independent samples. Let $D_{\rm build}$ fix the candidate family and correction rules, and let $D_{\rm score}$ select $\widehat a$ using a valid lower-bound rule. Candidate $a$ supplies corrected training labels with conditional mean $\bar t_a=h_a$; write $\widehat h_{\widehat a}$ for the student trained on these labels using $D_{\rm train}$. For $\delta_{\rm score},\delta_{\rm train}\in(0,1)$, suppose that, with probability at least $1-\delta_{\rm score}$, selection gives $\Gamma_{\widehat a}\ge \mathcal L_{\widehat a}$ and $G_{\bar t_{\widehat a}}\ge\Gamma_{\widehat a}$, and the radius condition $\|\widehat h_{\widehat a}-\bar t_{\widehat a}\|\le\Delta_{\widehat a}$ holds with probability at least $1-\delta_{\rm train}$ conditional on $D_{\rm build},D_{\rm score}$. The condition $G_{\bar t_{\widehat a}}\ge\Gamma_{\widehat a}$ holds when $c_{\widehat a}\in\range(\Lambda_{\widehat a})$ and $f^\star\in\mathcal F_{\beta_{\widehat a}}(\Lambda_{\widehat a})$; with audited budgets, the probability of $\mathcal E_\beta$ is included in $\delta_{\rm score}$. Then, with probability at least $1-\delta_{\rm score}-\delta_{\rm train}$,
\begin{equation}\label{eq:split_transfer}
\Risk(t)-\Risk(\widehat h_{\widehat a})
\ge \mathcal L_{\widehat a}-2M_{\widehat a}\Delta_{\widehat a}-\Delta_{\widehat a}^2,
\qquad
M_{\widehat a}=\norm{\bar t_{\widehat a}-f^\star}.
\end{equation}
If $|\bar t_{\widehat a}|,|f^\star|\le B$, then $M_{\widehat a}\le2B$, so a positive end-to-end lower bound is obtained when
\[
\mathcal L_{\widehat a}>4B\Delta_{\widehat a}+\Delta_{\widehat a}^2.
\]
\end{proposition}
The proof of \Cref{prop:split_transfer} is given in \Cref{app:selection}. This proposition is the step from selected correction to a trained student: sample splitting makes the selected correction fixed relative to the student-training sample, so the population lower bound can be combined with the ERM transfer bound. If selection and student training share data, an additional joint complexity term is required. A PAC-Bayes extension for large or continuous candidate families is stated and proved in \Cref{app:pacbayes}.

The same Hilbert-space mechanism also gives a preference-learning instance: the cyclic component of a weak preference flow gives a label-free lower bound only when target cyclic energy is independently bounded. The full statement, including the bounded-logit Bradley--Terry/logistic transfer inequality, is given in \Cref{app:hodge}.

\section{Experiments}
The experiments test the correction procedure rather than a general explanation of W2S: a controlled graph-signal model with known target variation, certified weak-label correction on CIFAR-10, and label-free selection with student transfer on ARC. Details are in \Cref{app:expdetails,app:cifar_cert,app:arc,app:llm_approx}.

\subsection{Controlled graph-signal regression}
The controlled experiment uses a finite semantic graph with paired nuisance copies and local circular edges. Target and teacher signals are generated in the graph-Laplacian eigenbasis, so the true validity budget $\beta$ and the teacher's constraint-violating component are known. We compare Markov smoothing, hard projection, the minimax resolvent, weak-label cross-validated graph smoothing, and an invalid pair-averaging control.

\begin{table}[!t]
\centering
\caption{Controlled graph-signal experiment. Panel A reports population risk reduction relative to the raw teacher, with mean $\pm$ standard deviation over 20 seeds; negative values indicate increased risk. The teacher error has unit norm, so the raw teacher has risk $1$. CV smooth is graph smoothing with its strength chosen by cross-validation on noisy weak labels. At $\beta=0$ the target is zero, so the pair control is valid there. Panel B reports finite-sample selection frequencies averaged over $\beta>0$ and seeds (invalid reduction is unadjusted minus VAC invalid frequency), with scores simulated by adding Gaussian noise to population quantities (\Cref{app:expdetails}).}
\label{tab:synthetic_results}
\scriptsize
\setlength{\tabcolsep}{1.5pt}
\renewcommand{\arraystretch}{1.08}
\begin{tabular*}{\linewidth}{@{\extracolsep{\fill}}lcccccc@{}}
\toprule
\multicolumn{7}{@{}l}{Panel A: population risk reduction}\\
$\beta$ & Raw & Markov $k=8$ & Hard proj. & Resolvent & CV smooth & Invalid pair\\
\midrule
0.0 & $0.000\pm0.000$ & $0.250\pm0.018$ & $\mathbf{1.000\pm0.000}$ & $\mathbf{1.000\pm0.000}$ & $0.140\pm0.159$ & $0.716\pm0.018$\\
0.05 & $0.000\pm0.000$ & $0.249\pm0.021$ & $0.201\pm0.153$ & $\mathbf{0.843\pm0.025}$ & $0.126\pm0.143$ & $0.492\pm0.061$\\
0.1 & $0.000\pm0.000$ & $0.245\pm0.024$ & $-2.194\pm0.613$ & $\mathbf{0.684\pm0.046}$ & $0.148\pm0.177$ & $-0.185\pm0.208$\\
0.2 & $0.000\pm0.000$ & $0.235\pm0.032$ & $-11.777\pm2.451$ & $\mathbf{0.438\pm0.073}$ & $0.103\pm0.149$ & $-2.899\pm0.784$\\
0.4 & $0.000\pm0.000$ & $\mathbf{0.195\pm0.049}$ & $-50.107\pm9.803$ & $0.193\pm0.083$ & $0.049\pm0.078$ & $-13.763\pm3.060$\\
0.8 & $0.000\pm0.000$ & $0.043\pm0.084$ & $-203.430\pm39.211$ & $\mathbf{0.064\pm0.062}$ & $0.028\pm0.057$ & $-57.241\pm12.104$\\
\midrule
\multicolumn{7}{@{}l}{Panel B: finite-sample selection frequencies, $\beta>0$}\\
$N$ & Unadj. best & VAC best & Unadj. invalid & VAC invalid & Invalid reduction & \\
\midrule
16 & 0.110 & 0.114 & 0.363 & 0.008 & 0.355 & \\
32 & 0.112 & 0.131 & 0.365 & 0.005 & 0.360 & \\
64 & 0.106 & 0.159 & 0.357 & 0.003 & 0.354 & \\
128 & 0.093 & 0.198 & 0.355 & 0.002 & 0.354 & \\
256 & 0.077 & 0.262 & 0.341 & 0.001 & 0.341 & \\
512 & 0.059 & 0.349 & 0.315 & 0.000 & 0.315 & \\
\bottomrule
\end{tabular*}
\end{table}

\Cref{tab:synthetic_results} is consistent with the three main predictions of the analysis. Exact-validity inconsistency is an exact risk-reduction statistic; hard projection becomes unsafe under approximate validity because it removes genuine target variation; and, under simulated estimation noise, one-sided conservative scoring sharply reduces selection of the invalid control. These results demonstrate a controlled failure regime for hard projection; they do not establish that projection performs this badly on real data. Ablations in \Cref{app:expdetails} show that treating approximate validity as exact over-smooths.

\subsection{Certified CIFAR-10 weak-label correction}\label{sec:cifar}
We test whether the guarantees can be realized on CIFAR-10 cats versus dogs \citep{krizhevsky2009cifar}. In each of ten seeds, a four-layer ConvNet weak teacher is trained on 500 labeled images per class, either with flip and crop augmentation (teacher A) or without augmentation (teacher B). With $t(x)=\Pr(\text{dog}\mid x)$ and $f^\star(x)\in\{0,1\}$, squared risk is half the two-class Brier score. In the reported runs, gold labels are used only for audits and verification; the experiment certifies corrected weak labels and does not train students, whose transfer would also require the radius condition of \Cref{prop:student_transfer}.

Horizontal flip $F$ is exactly valid: under the flip-symmetrized image law, $T=(I+F)/2$ is a reversible projection with $\beta=0$, so \Cref{thm:markov} gives $\Risk(t)-\Risk(Tt)=\E[(t(X)-t(FX))^2]/4$, which we certify from $2{,}200$ scoring images by an empirical-Bernstein bound \citep{maurer2009empirical} at $\delta=0.05$. For approximate validity, we use five label-free graphs on the $6{,}600$-image training pool: $\ell$-nearest-neighbor graphs on self-supervised DINOv2 features \citep{oquab2024dinov2} ($\ell=5,10$), on ImageNet ResNet-18 features, and on raw pixels, and a random graph as an invalid control. Each graph defines a reversible lazy walk; a teacher-blind audit of $200$ walk steps, using about $900$ gold labels per seed, bounds each budget, and the candidates are Markov smoothers and the resolvent of \Cref{thm:sharp_minimax} at the audited budget. Because the scores are exact on the finite pool, \Cref{thm:selection} applies with $\varepsilon_H=\varepsilon_S=0$; the graph certificates therefore concern risk on this pool, and exact computation replaces the independent scoring sample of \Cref{def:vac}. \Cref{app:cifar_cert} gives the protocol, which was written before the reported runs.

\begin{table}[!htbp]
\centering
\caption{Certified CIFAR-10 weak-label correction, mean $\pm$ sd over ten seeds: reductions in squared risk relative to the weak teacher; realized graph gains use gold labels, and realized flip gains equal the test-set inconsistency. Flip rows refer to the flip-symmetrized image law, verified on the test set; graph rows to the training pool. Full smoothing is $T^{16}$ on DINOv2 $\ell=5$.}
\label{tab:cifar_cert}
\footnotesize
\setlength{\tabcolsep}{2.0pt}
\renewcommand{\arraystretch}{1.08}
\begin{tabular*}{\linewidth}{@{\extracolsep{\fill}}llcc@{}}
\toprule
Constraint & Quantity & Teacher A & Teacher B\\
\midrule
-- & Teacher test accuracy; pool risk & $0.727\pm0.011$; $0.209\pm0.010$ & $0.664\pm0.005$; $0.305\pm0.005$\\
\midrule
Flip, $\beta=0$ & Certified gain & $0.0054\pm0.0006$ & $0.0516\pm0.0026$\\
 & Realized gain & $0.0071\pm0.0006$ & $0.0571\pm0.0024$\\
\midrule
Graphs, audited $\bar\beta$ & VAC certified gain & $0.0025\pm0.0008$ & $0.0185\pm0.0041$\\
 & VAC realized gain & $0.0261\pm0.0045$ & $0.0865\pm0.0086$\\
 & Unadjusted selection, realized & $-0.0416\pm0.0099$ & $0.0546\pm0.0047$\\
 & Full smoothing (uncertified), realized & $0.0869\pm0.0070$ & $0.1564\pm0.0020$\\
\bottomrule
\end{tabular*}
\end{table}

Every certificate in \Cref{tab:cifar_cert} is positive in all ten seeds and lies below the realized gain measured with gold labels; the selected graph's audited bound holds in every seed, and the joint audit in nine of ten. Selecting by raw inconsistency instead always picks the deepest smoothing on the invalid random graph, which increases teacher A's risk in every seed. VAC is therefore safe but conservative: its certificate is on average a tenth to a fifth of its realized gain, which is itself well below full smoothing on a DINOv2 graph. A post hoc decomposition (\Cref{app:cifar_cert}) attributes this gap to audit slack in the budget, to worst-case slack in the certificate, and to the minimax correction smoothing less than the actual target allows. An earlier run with only ImageNet, pixel, and random graphs abstained in every seed, because ImageNet neighbors change class about $16\%$ of the time against $6$--$7\%$ for DINOv2; the DINOv2 graphs and teacher B were then chosen from a gold-label pilot (\Cref{app:cifar_cert}). The flip certificate is close to the realized gain but small for teacher A, which was trained with flip augmentation.

\subsection{ARC language-model W2S experiment}\label{sec:arc}
We run VAC end to end on the Easy and Challenge subsets of the AI2 Reasoning Challenge (ARC) \citep{clark2018arc}, with Qwen3-1.7B as the weak teacher and Qwen3-4B as the student \citep{qwen2025qwen3}. A view of a question is a displayed option order $\pi\in S_n$ together with one of three label styles (A/B/C, 1/2/3, a/b/c), and teacher probabilities are mapped back to canonical answer identities. Let $P$ draw a question uniformly and a view uniformly. Every candidate constraint then averages the teacher over the orbits of a group action, so its operator $T_a$ is a $P$-self-adjoint projection, $T_a^2=T_a$, and \Cref{thm:markov} holds exactly with $\Risk(t)-\Risk(T_at)=H_a=\norm{(I-T_a)t}^2$. The candidates are cyclic rotations of the option order, all orders, all label styles, and all orders with all styles, each with $\beta=0$ because none changes the correct answer, together with an invalid control that averages over questions with the same number of options at the same view, whose budget is set to $\beta=1$ from $\norm{f^\star}^2=1$ without labels. Each rule is scored on the $869$ validation questions, disjoint from the training split used for correction and the student, by an empirical-Bernstein lower bound on $H_a$ \citep{maurer2009empirical} minus $2\beta_a$ times an upper bound on $\sqrt{H_a}$, with $\delta=0.05$ and a Bonferroni correction over the five rules (\Cref{thm:selection}). The protocol, the candidate set, and the success criteria were fixed before any teacher score was computed (\Cref{app:arc}).

\begin{table}[H]
\centering
\caption{ARC weak-label correction with Qwen3-1.7B. Scores are VAC's certified lower bounds from the validation split. Realized gains are reductions in squared risk under $P$ on the $3{,}548$ test questions, computed with gold labels, and label accuracy is that of the corrected label at the original order and style. The raw teacher's label accuracy is $0.834$.}
\label{tab:arc_vac}
\footnotesize
\setlength{\tabcolsep}{3.0pt}
\renewcommand{\arraystretch}{1.08}
\begin{tabular*}{\linewidth}{@{\extracolsep{\fill}}lcccc@{}}
\toprule
Constraint & $\beta$ & Certified score & Realized gain & Label accuracy\\
\midrule
Cyclic rotations of the order & $0$ & $0.041$ & $0.090$ & $0.863$\\
All orders & $0$ & $0.053$ & $0.105$ & $0.868$\\
All label styles & $0$ & $0.000$ & $0.029$ & $0.836$\\
All orders and styles (VAC pick) & $0$ & $\mathbf{0.055}$ & $0.108$ & $0.868$\\
Average over questions (invalid) & $1$ & $-1.060$ & $-0.449$ & $0.244$\\
\bottomrule
\end{tabular*}
\end{table}

VAC selects all orders and styles, and every certificate in \Cref{tab:arc_vac} lies below the realized gain. Selecting by raw inconsistency instead picks the invalid control, whose inconsistency ($0.73$) is far larger than that of any valid rule ($0.11$) and whose correction cuts label accuracy to $0.24$. \Cref{tab:arc_results} trains the student on each set of labels at the original order and style, with five paired seeds. The VAC student improves over Raw W2S on both subsets, by $1.90$ points on Easy ($[1.43,2.38]$) and $2.13$ on Challenge ($[1.14,3.13]$), and in every seed. The certificate concerns weak labels under the view-symmetrized law; transfer to the student is empirical, since the radius condition of \Cref{prop:student_transfer} is not certified.

\begin{table}[H]
\centering
\caption{ARC students (Qwen3-4B) on the combined test set, mean $\pm$ standard deviation over five paired training seeds, with paired $95\%$ intervals for differences from Raw W2S. Brier is the multiclass Brier score.}
\label{tab:arc_results}
\footnotesize
\setlength{\tabcolsep}{3.0pt}
\renewcommand{\arraystretch}{1.08}
\begin{tabular*}{\linewidth}{@{\extracolsep{\fill}}lcccc@{}}
\toprule
Student labels & Accuracy & Accuracy diff. (pp) & Brier & Brier diff.\\
\midrule
Raw W2S & $0.894\pm0.003$ & -- & $0.162\pm0.004$ & --\\
VAC & $0.913\pm0.001$ & $+1.98$ $[1.59,2.37]$ & $0.127\pm0.002$ & $-0.034$ $[-0.041,-0.028]$\\
Raw-inconsistency pick & $0.243\pm0.000$ & $-65.1$ & $0.750\pm0.000$ & $+0.589$\\
\bottomrule
\end{tabular*}
\end{table}

An earlier run that averaged over eight fixed orders, which do not form a group, gave the same student accuracy ($0.913$, \Cref{app:arc}). We also ran three approximately valid constraints on language models: rephrasing ARC questions, averaging over translations in Global-MMLU, and text-similarity graphs on AG News. VAC never selected a harmful rule there, but it also did not produce a clear student gain, and in two of the three it correctly abstained (\Cref{app:llm_approx}).

\section{Conclusion}
This work identified sufficient conditions under which independently specified semantic constraints yield label-free weak-label correction for weak-to-strong generalization: a weak predictor's violation of an independently valid constraint yields an observable lower bound on the risk reduction from correcting its labels, the minimax correction under a Laplacian validity budget is a resolvent filter that reduces to the identity when validity uncertainty is too large, and transfer bounds state when this gain survives student training. Controlled graph-signal experiments, certified CIFAR-10 weak-label correction, and ARC language-model experiments support this analysis: valid constraints enable label-free correction, certified on CIFAR-10 and on ARC, where the corrected labels also improve a stronger student, and invalid controls show why raw inconsistency is insufficient. Certified gains are a fraction of realized gains, the price of a guarantee that must cover the least-favorable target. On language models, approximately valid constraints have so far been handled safely but have not produced a clear student gain (\Cref{app:llm_approx}).

\section*{Acknowledgements}
This work was partially supported by NSF IIS 2347592, 2348169, DBI 2405416, CCF 2348306, CNS 2347617, RISE 2536663.

\section*{Competing Interests Disclosure}
The authors declare no competing interests.

\clearpage

\bibliography{w2s} 
\bibliographystyle{plainnat} 

\clearpage

\appendix
\crefalias{section}{appendix}

\section[Proof of Theorem 1]{Proof of \Cref{thm:markov}}\label{app:markov}
The proof uses stationarity, reversibility, and the spectral calculus for the self-adjoint contraction $0\preceq T\preceq I$. The first step identifies the observable trajectory quantity with the quadratic form $C_k(t)$. Since the chain is stationary, both $X_0$ and $X_{2k}$ have marginal distribution $P$. Since the transition from $X_0$ to $X_{2k}$ is $K^{2k}$, the cross term satisfies
\[
\E[t(X_0)t(X_{2k})]
=\int t(x)(T^{2k}t)(x)\,dP(x)
=\ip{t}{T^{2k}t}.
\]
Therefore
\[
\frac12\E\bigl(t(X_0)-t(X_{2k})\bigr)^2
=\norm{t}^2-\ip{t}{T^{2k}t}
=\ip{t}{(I-T^{2k})t}=C_k(t),
\]
which proves the identity in \eqref{eq:Ck}. Now let $\tilde t_k=T^kt$. Expanding the two squared risks gives
\[
\begin{aligned}
\Risk(t)-\Risk(\tilde t_k)
&=\norm{t-f^\star}^2-\norm{T^kt-f^\star}^2\\
&=\norm{t}^2-\norm{T^kt}^2-2\ip{t-T^kt}{f^\star}.
\end{aligned}
\]
Because $T$ is self-adjoint, $\norm{T^kt}^2=\ip{T^kt}{T^kt}=\ip{t}{T^{2k}t}$. Therefore the first two terms in the last line equal $C_k(t)$, and
\[
\Risk(t)-\Risk(\tilde t_k)=C_k(t)-2\ip{(I-T^k)t}{f^\star}.
\]
This proves \eqref{eq:markov_master}. If $\Lambda f^\star=0$, then $Tf^\star=f^\star$ and $T^kf^\star=f^\star$. Self-adjointness then gives
\[
\ip{(I-T^k)t}{f^\star}
=\ip{t}{(I-T^k)f^\star}=0,
\]
so \eqref{eq:exact_markov} follows. Under approximate validity, set $c_k=(I-T^k)t$. The vector $c_k$ has no fixed-point component. Indeed, if $g\in\ker(\Lambda)$, then $Tg=g$ and
\[
\ip{c_k}{g}=\ip{(I-T^k)t}{g}=\ip{t}{(I-T^k)g}=0.
\]
In fact, $c_k=\Lambda\sum_{r=0}^{k-1}T^rt\in\range(\Lambda)$, so
\[
\ip{c_k}{f^\star}
=\ip{(\Lambda^\dagger)^{1/2}c_k}{\Lambda^{1/2}f^\star}
\]
is valid. Cauchy--Schwarz and $\norm{\Lambda^{1/2}f^\star}\le\beta$ give
\[
|\ip{c_k}{f^\star}|
\le \norm{(\Lambda^\dagger)^{1/2}c_k}\norm{\Lambda^{1/2}f^\star}
\le \beta A_k(t).
\]
Together with \eqref{eq:markov_master}, this proves
\[
\Risk(t)-\Risk(\tilde t_k)\ge C_k(t)-2\beta A_k(t).
\]
It remains to derive the auxiliary bound $A_k(t)\le\sqrt{kC_k(t)}$. Suppose first that $T$ has an orthonormal eigenbasis $Tu_j=\mu_ju_j$ with $\mu_j\in[0,1]$, and write $t=\sum_jt_ju_j$. Then
\[
A_k(t)^2=\sum_j\frac{(1-\mu_j^k)^2}{1-\mu_j}t_j^2,\qquad
C_k(t)=\sum_j(1-\mu_j^{2k})t_j^2.
\]
Terms with $\mu_j=1$ are interpreted as zero, as prescribed by the Moore--Penrose inverse.
For $\mu\in[0,1)$,
\[
\frac{(1-\mu^k)^2}{1-\mu}
=(1+\mu+\cdots+\mu^{k-1})(1-\mu^k)
\le k(1-\mu^k)\le k(1-\mu^{2k}),
\]
so $A_k(t)^2\le kC_k(t)$. The general self-adjoint case follows by applying the same scalar inequality under the spectral measure of $T$. This completes the proof of \eqref{eq:approx_markov}.

The finite-query estimate \eqref{eq:finite_query_bound} is a direct concentration consequence. Each
\[
Z_i=\frac12\bigl(t(X_0^{(i)})-t(X_{2k}^{(i)})\bigr)^2
\]
has mean $C_k(t)$ and lies in $[0,2B^2]$ when $|t|\le B$. Hoeffding's inequality yields
\[
\Pr\{\widehat C_k-C_k(t)\ge r\}\le \exp\!\left(-\frac{2Nr^2}{(2B^2)^2}\right),
\]
and the stated radius follows by solving for probability $\alpha$. Plugging this lower confidence bound into \eqref{eq:approx_markov} is valid whenever the resulting value is positive: the map $C\mapsto C-2\beta\sqrt{kC}$ is increasing for $C>k\beta^2$, and a positive value at the lower bound forces it to exceed $4k\beta^2$. The sharper penalty $A_k(t)$ can also be estimated from trajectories, since $A_k(t)^2=\sum_{r=0}^{k-1}\{\ip{t}{T^rt}-\ip{t}{T^{k+r}t}\}$ and $\ip{t}{T^mt}=\E[t(X_0)t(X_m)]$; using an estimated $A_k$ in \eqref{eq:approx_markov} requires an upper confidence bound on it, obtained in the same way.

\section[Proof of Proposition 1]{Proof of \Cref{prop:student_transfer}}
\label{app:student_transfer}

We work conditionally on any data used to construct or select the corrected label
\(\bar t\). Thus \(\bar t\) is fixed relative to the student-training sample.
All norms and inner products are in \(L^2(P)\). Define
\[
G_{\bar t}
:=
\Risk(t)-\Risk(\bar t)
=
\norm{t-f^\star}^2-\norm{\bar t-f^\star}^2 .
\]

First we prove the deterministic transfer identity. Let
\[
e=\widehat h-\bar t .
\]
Then
\[
\Risk(\widehat h)
=
\norm{\widehat h-f^\star}^2
=
\norm{\bar t-f^\star+e}^2
=
\Risk(\bar t)
+
2\ip{\bar t-f^\star}{e}
+
\norm{e}^2 .
\]
Subtracting from \(\Risk(t)\) gives the exact identity
\[
\Risk(t)-\Risk(\widehat h)
=
G_{\bar t}
-
2\ip{\bar t-f^\star}{e}
-
\norm{e}^2 .
\]
Consequently, if \(G_{\bar t}\ge \Gamma\), \(\norm{e}\le\Delta\), and
\[
M:=\norm{\bar t-f^\star},
\]
then Cauchy--Schwarz gives
\[
\Risk(t)-\Risk(\widehat h)
\ge
\Gamma-2M\Delta-\Delta^2 .
\]
This radius-only lower bound is sharp: if one only knows
\(\norm{e}\le\Delta\), equality can be attained when \(e\) has norm
\(\Delta\) and is aligned with \(\bar t-f^\star\).

If \(\Gamma>0\), the right-hand side is positive exactly when
\[
\Delta
<
\tau(\Gamma,M)
:=
\sqrt{M^2+\Gamma}-M .
\]
Indeed,
\[
\Gamma-2M\Delta-\Delta^2>0
\quad\Longleftrightarrow\quad
\Delta<\sqrt{M^2+\Gamma}-M .
\]
Moreover, since \(2M\tau+\tau^2=\Gamma\), if
\(\Delta\le \rho\tau\) for some \(\rho\in[0,1]\), then
\[
2M\Delta+\Delta^2
\le
2M\rho\tau+\rho^2\tau^2
\le
\rho(2M\tau+\tau^2)
=
\rho\Gamma .
\]
Therefore
\[
\Risk(t)-\Risk(\widehat h)\ge (1-\rho)\Gamma .
\]

The radius condition follows from approximate empirical risk minimization. Conditional on the construction and selection data, let $\mathcal S\subset L^2(P)$ be a fixed nonempty student hypothesis class, and let $(X_i,Y_i)_{i=1}^n$ be independent and identically distributed with law $Q$, $X$-marginal $P$, $\E_Q[Y\mid X]=\bar t(X)$, and $\E_QY^2<\infty$. For a function $g$ of $(X,Y)$, write $Qg=\E_Qg(X,Y)$ and $Q_ng=n^{-1}\sum_{i=1}^n g(X_i,Y_i)$. Define the pseudo-label risks
\[
\widehat{\mathcal Q}_n(h)
=
\frac1n\sum_{i=1}^n (h(X_i)-Y_i)^2,
\qquad
\mathcal Q(h)
=
\E[(h(X)-Y)^2].
\]
Because
\[
Y=\bar t(X)+\xi,
\qquad
\E[\xi\mid X]=0,
\]
we have
\[
\begin{aligned}
\mathcal Q(h)
&=
\E[(h(X)-\bar t(X)-\xi)^2]  \\
&=
\norm{h-\bar t}^2
+
\E[\xi^2]
-
2\E[(h(X)-\bar t(X))\xi]  \\
&=
\norm{h-\bar t}^2+\E[\xi^2].
\end{aligned}
\]
The cross term vanishes because
\[
\E[(h(X)-\bar t(X))\xi]
=
\E[(h(X)-\bar t(X))\E(\xi\mid X)]
=
0 .
\]

Assume the minimum below is attained, and set
\[
h_{\mathcal S}\in\argmin_{h\in\mathcal S}\norm{h-\bar t}^2,
\qquad
a_{\mathcal S}:=\norm{h_{\mathcal S}-\bar t}^2 .
\]
Then the decomposition above implies
\[
\mathcal Q(h)-\mathcal Q(h_{\mathcal S})
=
\norm{h-\bar t}^2-a_{\mathcal S}.
\]
Let $\widehat h\in\mathcal S$ be an approximate ERM with optimization tolerance $\epsilon_{\rm opt}\ge0$, so that
\[
\widehat{\mathcal Q}_n(\widehat h)
\le
\inf_{h\in\mathcal S}\widehat{\mathcal Q}_n(h)+\epsilon_{\rm opt}.
\]
Comparing the infimum with \(h_{\mathcal S}\), we obtain
\[
Q_n\!\left[
(\widehat h-Y)^2-(h_{\mathcal S}-Y)^2
\right]
\le
\epsilon_{\rm opt}.
\]
Define the excess empirical-process error
\[
\epsilon_n
=
\sup_{h\in\mathcal S}
\left|
(Q-Q_n)
\left[
(h-Y)^2-(h_{\mathcal S}-Y)^2
\right]
\right|.
\]
Applying this definition to \(h=\widehat h\) and using the empirical comparison,
\[
\begin{aligned}
\mathcal Q(\widehat h)-\mathcal Q(h_{\mathcal S})
&=
(Q-Q_n)
\left[
(\widehat h-Y)^2-(h_{\mathcal S}-Y)^2
\right] \\
&\quad+
Q_n
\left[
(\widehat h-Y)^2-(h_{\mathcal S}-Y)^2
\right] \\
&\le
\epsilon_n+\epsilon_{\rm opt}.
\end{aligned}
\]
Combining this with
\[
\mathcal Q(h)-\mathcal Q(h_{\mathcal S})
=
\norm{h-\bar t}^2-a_{\mathcal S}
\]
gives
\[
\norm{\widehat h-\bar t}^2
\le
a_{\mathcal S}+\epsilon_n+\epsilon_{\rm opt}
=:
\Delta^2 .
\]
Because $M$ involves $f^\star$ and $\epsilon_n$ is a random supremum, this radius condition cannot be checked from weak-teacher queries alone; it requires held-out labels or a uniform-convergence bound for $\mathcal S$. Substituting this radius into the deterministic transfer bound proves
\[
\Risk(t)-\Risk(\widehat h)
\ge
\Gamma-2\norm{\bar t-f^\star}\Delta-\Delta^2 .
\]

Finally, if \(|\bar t|\le B\) and \(|f^\star|\le B\), then
\[
M=\norm{\bar t-f^\star}\le 2B .
\]
Thus the lower bound is positive whenever
\[
\Gamma>4B\Delta+\Delta^2 .
\]
Equivalently, the bounded-output transfer radius is
\[
\Delta<\sqrt{4B^2+\Gamma}-2B .
\]

\section[Proof of Theorem 2]{Proof of \Cref{thm:sharp_minimax}}\label{app:minimax}
The proof is a minimax calculation over the correction vector. For any corrected label $h$, write $c=t-h$, so optimizing over $h$ is equivalent to optimizing over the removed component $c$. Then for every candidate target $f$,
\[
\norm{t-f}^2-\norm{h-f}^2
=\norm{t-f}^2-\norm{t-c-f}^2
=2\ip{t}{c}-\norm{c}^2-2\ip{c}{f}.
\]
Therefore
\begin{equation}\label{eq:app_Psi_c}
\Psi_\Lambda(h;t,\beta)=2\ip{t}{c}-\norm{c}^2-2\sup_{\norm{\Lambda^{1/2}f}\le\beta}\ip{c}{f}.
\end{equation}
The constraint does not restrict $\ker(\Lambda)$, so the nullspace component must be preserved. If $\Pi_0c\ne0$, then one can take $f=\gamma\Pi_0c$ with arbitrarily large $\gamma>0$. This target remains feasible because $\Lambda^{1/2}\Pi_0c=0$, while $\ip{c}{f}=\gamma\norm{\Pi_0c}^2$ diverges. Hence the supremum in \eqref{eq:app_Psi_c} is infinite and $\Psi_\Lambda(h;t,\beta)=-\infty$. Thus every rule with finite worst-case gain must satisfy $\Pi_0c=0$, equivalently $\Pi_0h=\Pi_0t$.

Once $c\perp\ker(\Lambda)$, the adversary acts only on the positive subspace of $\Lambda$. Writing $\ip{c}{f}=\ip{(\Lambda^\dagger)^{1/2}c}{\Lambda^{1/2}f}$ on this subspace and applying Cauchy--Schwarz gives
\[
\sup_{\norm{\Lambda^{1/2}f}\le\beta}\ip{c}{f}
=\beta\norm{(\Lambda^\dagger)^{1/2}c},
\]
with equality for $f_c=\beta \Lambda^\dagger c/\norm{(\Lambda^\dagger)^{1/2}c}$ when $c\ne0$. Thus the support-function calculation identifies the worst-case target in the validity class. Hence every correction with finite worst-case gain has
\begin{equation}\label{eq:Jc}
\Psi_\Lambda(h;t,\beta)=g(c):=2\ip{t}{c}-\norm{c}^2-2\beta\norm{(\Lambda^\dagger)^{1/2}c}.
\end{equation}
This also proves the minimax attainment statement: the infimum is attained by an explicit target in $\mathcal F_\beta(\Lambda)$.

It remains to maximize $g(c)$ over $c\perp\ker(\Lambda)$. The boundary cases explain the assumption $0<\beta<\norm{\Lambda^{1/2}t}$. If $\beta\ge\norm{\Lambda^{1/2}t}$, then
\[
\ip{t}{c}=\ip{\Lambda^{1/2}t}{(\Lambda^\dagger)^{1/2}c}
\le \norm{\Lambda^{1/2}t}\norm{(\Lambda^\dagger)^{1/2}c}\le \beta\norm{(\Lambda^\dagger)^{1/2}c},
\]
so $g(c)\le-\norm{c}^2\le0$, with equality at $c=0$, i.e. $h=t$. If $\beta=0$, then $g(c)=2\ip{t}{c}-\norm{c}^2$ and is uniquely maximized by $c=\Pi_+t$, giving $h^\star=\Pi_0t$ and value $\norm{\Pi_+t}^2$.

Assume now that $0<\beta<\norm{\Lambda^{1/2}t}$. The function $g$ is strictly concave, since it is a linear term plus $-\norm{c}^2$ and the concave term $-2\beta\norm{(\Lambda^\dagger)^{1/2}c}$. The origin is not optimal in this regime: moving in a small positive multiple of $\Lambda t$ gives a first-order gain proportional to $\norm{\Lambda^{1/2}t}-\beta>0$. Therefore the maximizer is nonzero, and any nonzero stationary point is the unique global maximizer. For $c\ne0$,
\[
\nabla_{\Pi_+\mathcal H}g(c)=2\Pi_+t-2c-2\beta\frac{\Lambda^\dagger c}{\norm{(\Lambda^\dagger)^{1/2}c}},
\]
where the gradient is taken within $\Pi_+\mathcal H$. Setting it to zero and defining $\theta=\beta/\norm{(\Lambda^\dagger)^{1/2}c}>0$ gives
\[
\Pi_+t=c+\theta \Lambda^\dagger c,\qquad \Lambda t=(\Lambda+\theta I)c,\qquad c=(\Lambda+\theta I)^{-1}\Lambda t.
\]
Thus the optimal correction is $c=(\Lambda+\theta I)^{-1}\Lambda t$. Therefore, in spectral coordinates,
\[
c_j=\frac{\lambda_j}{\lambda_j+\theta}t_j,\qquad
h_j=t_j-c_j=\frac{\theta}{\lambda_j+\theta}t_j,
\]
which is \eqref{eq:hstar}. It remains to determine $\theta$. The definition $\theta=\beta/\norm{(\Lambda^\dagger)^{1/2}c}$ yields
\[
\beta^2=\theta^2\norm{(\Lambda^\dagger)^{1/2}c}^2
=\theta^2\sum_{\lambda_j>0}\frac{\lambda_jt_j^2}{(\lambda_j+\theta)^2}.
\]
This scalar equation has a unique solution. Indeed,
\[
\phi(\theta)=\theta^2\sum_{\lambda_j>0}\frac{\lambda_jt_j^2}{(\lambda_j+\theta)^2}
\]
is continuous, strictly increasing on every nonzero teacher component, satisfies $\phi(0+)=0$, and satisfies $\phi(\infty)=\norm{\Lambda^{1/2}t}^2$. Since $0<\beta<\norm{\Lambda^{1/2}t}$, the equation $\phi(\theta)=\beta^2$ has exactly one solution. This proves existence and uniqueness of $\theta$. Finally, substituting the optimizer back into $g$ gives
\[
\begin{aligned}
g(c^\star)
&=2\ip{t}{c^\star}-\norm{c^\star}^2-2\beta\norm{(\Lambda^\dagger)^{1/2}c^\star}\\
&=\sum_{\lambda_j>0}
\left[\frac{2\lambda_j}{\lambda_j+\theta}
-\frac{\lambda_j^2}{(\lambda_j+\theta)^2}
-\frac{2\theta\lambda_j}{(\lambda_j+\theta)^2}\right]t_j^2\\
&=\sum_{\lambda_j>0}\left(\frac{\lambda_j}{\lambda_j+\theta}\right)^2t_j^2,
\end{aligned}
\]
where $\theta=\beta/\norm{(\Lambda^\dagger)^{1/2}c^\star}$. This proves \eqref{eq:sharp_gain}. The fixed-correction formula \eqref{eq:fixed_correction_formula} is \eqref{eq:Jc}; taking $c=\Pi_+t$ gives the hard-projection identity \eqref{eq:hard_projection_gain}. If that expression is negative, the adversarial target above satisfies $\norm{\Pi_0t-f_c}^2>\norm{t-f_c}^2$.

For the saddle-point statement, fix $f$: the supremum of $\norm{t-f}^2-\norm{h-f}^2$ over $h$ is attained at $h=f$ with value $\norm{t-f}^2$, so the min--max value is the squared distance from $t$ to $\mathcal F_\beta(\Lambda)$. The constrained minimizer leaves $\Pi_0t$ unchanged and, by the Lagrange condition $(I+\mu\Lambda)f=t$ with $\mu=1/\theta$, has coordinates $\theta t_j/(\lambda_j+\theta)$ on $\Pi_+\mathcal H$; the active constraint $\norm{\Lambda^{1/2}f}=\beta$ is exactly \eqref{eq:theta_full}, so the minimizer is $h^\star$ and the min--max value is $\norm{t-h^\star}^2=\sum_{\lambda_j>0}(\lambda_j/(\lambda_j+\theta))^2t_j^2$, which equals \eqref{eq:sharp_gain}. Finally, the least-favorable target for $h^\star$ from the support-function step, shifted by $\Pi_0t$, has coordinates $\beta c^\star_j/(\lambda_j\norm{(\Lambda^\dagger)^{1/2}c^\star})=\theta t_j/(\lambda_j+\theta)$ on $\Pi_+\mathcal H$, which is again $h^\star$.

\section[Proof of Proposition 2]{Proof of \Cref{prop:stochastic_teacher}}\label{app:stochastic}
The proof of \cref{prop:stochastic_teacher} is carried out on the positive subspace of $\Lambda$. The nullspace mean is preserved as in the deterministic minimax theorem because the validity class imposes no restriction on target variation in $\ker(\Lambda)$. Thus the only coordinates to optimize are those with $\lambda_j>0$. Let $S_su_j=s_ju_j$ and write $\zeta_j=\ip{\zeta}{u_j}$, so $\nu_j=\E\zeta_j^2=\ip{u_j}{\Sigma u_j}$.

For a fixed spectral smoother, the expected gain satisfies the following identity. No simultaneous diagonalization of $\Sigma$ and $\Lambda$ is needed:
\[
\E\norm{Y-f}^2=\norm{t-f}^2+\operatorname{tr}(\Sigma),
\qquad
\E\norm{S_sY-f}^2=\norm{S_st-f}^2+\operatorname{tr}(S_s^2\Sigma),
\]
and, since $S_s$ is diagonal in the $\Lambda$-eigenbasis,
\[
\operatorname{tr}\{(I-S_s^2)\Sigma\}
=\sum_j(1-s_j^2)\ip{u_j}{\Sigma u_j}
=\sum_j(1-s_j^2)\nu_j.
\]
The mean part is deterministic after averaging over $\zeta$:
\[
\norm{t-f}^2-\norm{S_st-f}^2
=\sum_j(1-s_j^2)t_j^2-2\sum_j(1-s_j)t_jf_j.
\]
Taking the infimum over targets with $\sum_j\lambda_jf_j^2\le\beta^2$ subtracts the supremum of the last linear term. This is the support function of the validity ellipsoid, and Cauchy--Schwarz gives
\[
\sup_{\sum_j\lambda_jf_j^2\le\beta^2}\sum_j(1-s_j)t_jf_j
=
\beta\left(\sum_j\frac{(1-s_j)^2t_j^2}{\lambda_j}\right)^{1/2}.
\]
This proves \eqref{eq:stoch_gain_main}.

It remains to maximize the gain. If $t_j=0$, the coordinate does not enter the adversarial penalty because it carries no target-dependent mean. Its only contribution is $(1-s_j^2)\nu_j$, so every maximizer sets $s_j=0$ when $\nu_j>0$; if $\nu_j=0$, the coordinate is irrelevant. On the remaining mean-carrying set $J=\{j:t_j\ne0\}$, set $q_j=1-s_j\in[0,1]$, where $q_j$ is the coordinate-wise correction coefficient, and define
\[
D(q)=\sum_{j\in J}\frac{q_j^2t_j^2}{\lambda_j}.
\]
Ignoring constants independent of $q$, the objective on $J$ becomes
\begin{equation}\label{eq:stoch_Fq}
F(q)=\sum_{j\in J}a_j(2q_j-q_j^2)-2\beta\sqrt{D(q)},
\qquad
a_j=t_j^2+\nu_j>0.
\end{equation}
The function $F$ is concave on $[0,1]^J$, since the first term is a strictly concave quadratic and the second term is the negative of a norm. The threshold $\beta_c$ is obtained by comparing the linear gain term with the adversarial penalty. For every $q$,
\[
\sum_{j\in J}a_jq_j
\le
\left(\sum_{j\in J}\frac{\lambda_ja_j^2}{t_j^2}\right)^{1/2}
\left(\sum_{j\in J}\frac{q_j^2t_j^2}{\lambda_j}\right)^{1/2}
=\beta_c\sqrt{D(q)}.
\]
If $\beta\ge\beta_c$, then
\[
F(q)
=2\sum_ja_jq_j-\sum_ja_jq_j^2-2\beta\sqrt{D(q)}
\le -\sum_ja_jq_j^2\le0,
\]
and the value zero is attained by $q=0$, equivalently $s_j=1$ for all $j\in J$. Thus when the validity budget is too large, no correction of mean-carrying modes has positive minimax value. At the other boundary, if $\beta=0$, then \eqref{eq:stoch_Fq} becomes $\sum_ja_j(2q_j-q_j^2)$, which is maximized at $q_j=1$, equivalently $s_j=0$, for every $j\in J$.

Assume now that $0<\beta<\beta_c$. The point $q=0$ is not optimal because the directional derivative along $v_j=\lambda_ja_j/t_j^2$ is positive at the origin. At any optimum with $D(q)>0$, no coordinate can lie on the boundary of $[0,1]$. If $q_j=0$, then $\partial F/\partial q_j=2a_j>0$; if $q_j=1$, then $\partial F/\partial q_j=-2\beta t_j^2/(\lambda_j\sqrt{D(q)})<0$. Hence the unique optimum is interior, and it is characterized by first-order conditions. Differentiating \eqref{eq:stoch_Fq} gives
\[
0=\frac{\partial F}{\partial q_j}
=2a_j(1-q_j)-2\beta\frac{q_jt_j^2}{\lambda_j\sqrt{D(q)}}.
\]
Since $s_j=1-q_j$ and $\eta=\sqrt{D(q)}/\beta>0$, this becomes
\[
a_js_j=\frac{q_jt_j^2}{\eta\lambda_j},
\qquad
s_j=\frac{t_j^2}{t_j^2+\eta\lambda_ja_j}.
\]
Substituting $q_j=1-s_j=\eta\lambda_ja_j/(t_j^2+\eta\lambda_ja_j)$ into $D(q)=\eta^2\beta^2$ gives
\[
\beta^2
=\sum_{j\in J}\frac{\lambda_jt_j^2a_j^2}{(t_j^2+\eta\lambda_ja_j)^2},
\]
which is \eqref{eq:stoch_filter_main}. The right-hand side is continuous and strictly decreasing in $\eta>0$, with limit $\beta_c^2$ as $\eta\downarrow0$ and limit zero as $\eta\to\infty$. Thus the scalar equation has exactly one solution whenever $0<\beta<\beta_c$, and the corresponding interior point is the unique maximizer by concavity.

\section[Proof of Theorem 3 and Proposition 3]{Proof of \Cref{thm:selection} and \Cref{prop:split_transfer}}\label{app:selection}
We first prove the confidence-score selection theorem. Work on the event in \eqref{eq:score_conf_event} and the event $\beta_a\le\bar\beta_a\le\beta_a+\varepsilon_\beta$ for all $a$. Since $\underline H_a\le H_a$ and $\overline S_a\ge S_a$,
\[
\mathcal L_a
=
\underline H_a-2\bar\beta_a\overline S_a
\le
H_a-2\bar\beta_aS_a
\le
H_a-2\beta_aS_a
=
\Gamma_a .
\]
Thus each selected score is a valid lower bound. The same event also gives
\[
\mathcal L_a
\ge
H_a-\varepsilon_H-2\bar\beta_a(S_a+\varepsilon_S)
=
H_a-2\bar\beta_aS_a-\varepsilon_H-2\bar\beta_a\varepsilon_S .
\]
Let $a^\star\in\argmax_a\Gamma_a$. Since $\widehat a$ maximizes $\mathcal L_a$ and $\Gamma_{\widehat a}\ge\mathcal L_{\widehat a}$,
\[
\Gamma_{\widehat a}
\ge
\mathcal L_{\widehat a}
\ge
\mathcal L_{a^\star}
\ge
\Gamma_{a^\star}
-\varepsilon_H
-2\bar\beta_{\max}\varepsilon_S
-2(\bar\beta_{a^\star}-\beta_{a^\star})S_{a^\star}.
\]
Using $\bar\beta_a-\beta_a\le\varepsilon_\beta$ and $S_a\le S_{\max}$ proves \eqref{eq:oracle_beta}. For exact budgets, $\varepsilon_\beta=0$. A union bound gives the stated probability when score and budget events are obtained separately.

For the bounded empirical instantiation, condition on the candidate construction and let $Z_1,\ldots,Z_N$ be independent and identically distributed scoring observations. Assume fixed estimators $U_a(Z),V_a(Z)$ satisfy $\E U_a=H_a$, $\E V_a=D_a$, $|U_a|\le B_U$, and $0\le V_a\le B_V$, for constants $B_U,B_V>0$. Set
\[
\widehat H_a=\frac1N\sum_{i=1}^NU_a(Z_i),
\qquad
\widehat D_a=\frac1N\sum_{i=1}^NV_a(Z_i).
\]
Hoeffding and a union bound give $|\widehat H_a-H_a|\le r_H$ and $|\widehat D_a-D_a|\le r_D$ for all $a$, where
\[
r_H=B_U\sqrt{\frac{2\log(4|\mathcal A|/\delta)}{N}},
\qquad
r_D=B_V\sqrt{\frac{\log(4|\mathcal A|/\delta)}{2N}}.
\]
Then $\underline H_a=\widehat H_a-r_H$ satisfies $H_a-2r_H\le\underline H_a\le H_a$, and $\overline S_a=\sqrt{\widehat D_a+r_D}$ satisfies
\[
S_a\le\overline S_a\le\sqrt{D_a+2r_D}\le S_a+\sqrt{2r_D}.
\]
Thus one may take $\varepsilon_H=2r_H$ and $\varepsilon_S=\sqrt{2r_D}$.

For \cref{prop:split_transfer}, sample splitting makes the selected correction fixed relative to the data used for student training. Condition first on $D_{\rm build}$, so the candidate family and correction rules are fixed. By the assumed scoring guarantee on the independent sample $D_{\rm score}$, with probability at least $1-\delta_{\rm score}$ the selected candidate satisfies $\Gamma_{\widehat a}\ge\mathcal L_{\widehat a}$ and $G_{\bar t_{\widehat a}}\ge\Gamma_{\widehat a}$. On this event, condition further on $D_{\rm score}$. The selected corrected-label mean $\bar t_{\widehat a}=h_{\widehat a}$ is now fixed relative to the independent student-training data $D_{\rm train}$, so \cref{prop:student_transfer} applies conditionally and gives, with probability at least $1-\delta_{\rm train}$,
\[
\Risk(t)-\Risk(\widehat h_{\widehat a})
\ge
\Gamma_{\widehat a}-2M_{\widehat a}\Delta_{\widehat a}-\Delta_{\widehat a}^2.
\]
Combining the two inequalities and taking a union bound proves \eqref{eq:split_transfer}. If the same sample is used both to select $\widehat a$ and to train $\widehat h$, this conditioning argument no longer applies; one must instead control a joint empirical-process term over pairs $(a,h)\in\mathcal A\times\mathcal S$, or include the appropriate finite-$|\mathcal A|$, covering-number, or PAC-Bayes complexity penalty.

\section{PAC-Bayes extension for label-free selection}\label{app:pacbayes}
For a large or continuous candidate family, a finite union bound can be too crude or inapplicable. Condition on the candidate construction, and fix a prior $\pi$ independently of the scoring sample. Let $Z_1,\ldots,Z_N$ be independent and identically distributed scoring observations, with $N\ge1$, and let $U_a(Z),V_a(Z)$ be unbiased estimators of $H_a,D_a$. For a data-dependent posterior $\rho$, write $\E_\rho$ for expectation over $a\sim\rho$, and let $\KL(\rho\|\pi)$ denote Kullback--Leibler divergence, infinite when $\rho$ is not absolutely continuous with respect to $\pi$. Define
\[
\widehat H(\rho)=\E_\rho\frac1N\sum_{i=1}^NU_a(Z_i),
\qquad
\widehat D(\rho)=\E_\rho\frac1N\sum_{i=1}^NV_a(Z_i).
\]
Assume $\beta_{\max}:=\sup_{a\in\mathcal A}\beta_a<\infty$, and set $\Gamma(\rho)=\E_\rho H_a-2\beta_{\max}\sqrt{\E_\rho D_a}$. The following bound replaces the finite $\log|\mathcal A|$ term by posterior complexity.

\begin{proposition}[PAC-Bayes lower bound for label-free selection]\label{prop:pacbayes_selection}
Assume $|U_a|\le B_U$ and $0\le V_a\le B_V$ for fixed constants $B_U,B_V>0$. For $\delta\in(0,1)$, set
\[
\kappa_N(\rho,\delta)=\KL(\rho\|\pi)+\log(4\sqrt N/\delta).
\]
With probability at least $1-\delta$, uniformly for all posteriors $\rho$ with finite $\KL(\rho\|\pi)$,
\begin{equation}\label{eq:pacbayes_main}
\Gamma(\rho)\ge \widehat H(\rho)-B_U\sqrt{\frac{2\kappa_N(\rho,\delta)}{N}}
-2\beta_{\max}\sqrt{\widehat D(\rho)+B_V\sqrt{\frac{\kappa_N(\rho,\delta)}{2N}}}.
\end{equation}
If the algorithm outputs the well-defined mean predictor $h_\rho=\E_\rho h_a$, each candidate in the support of $\rho$ satisfies $c_a\in\range(\Lambda_a)$, and the validity budgets hold simultaneously for these candidates, then convexity of squared risk implies $\Risk(t)-\Risk(h_\rho)\ge\Gamma(\rho)$.
\end{proposition}

We apply the PAC-Bayes-kl argument to bounded observations. Let $W_a(Z)\in[0,1]$, $m_a=\E W_a(Z)$, and $\widehat m_a=N^{-1}\sum_iW_a(Z_i)$. Write $\operatorname{kl}(p\|q)=p\log(p/q)+(1-p)\log((1-p)/(1-q))$ for binary relative entropy, with the usual boundary conventions. The bounded-variable exponential-moment inequality gives
\[
\E\exp\{N\operatorname{kl}(\widehat m_a\|m_a)\}\le 2\sqrt N.
\]
This is the bound of \citet{maurer2004note} for $N\ge8$. For $1\le N<8$, the same bound follows by evaluating the Bernoulli upper bound $\sum_{j=0}^N\binom Nj(j/N)^j(1-j/N)^{N-j}$, with $0^0=1$. Integrating over $\pi$ and applying Markov's inequality gives, with probability at least $1-\delta/2$,
\[
\E_\pi\exp\{N\operatorname{kl}(\widehat m_a\|m_a)\}\le4\sqrt N/\delta.
\]
On this event, the change-of-measure inequality and joint convexity of binary relative entropy yield, simultaneously for all posteriors with finite divergence,
\[
N\operatorname{kl}(\E_\rho\widehat m_a\|\E_\rho m_a)
\le N\E_\rho\operatorname{kl}(\widehat m_a\|m_a)
\le\kappa_N(\rho,\delta).
\]
Pinsker's inequality, $\operatorname{kl}(p\|q)\ge2(p-q)^2$, therefore gives
\[
\bigl|\E_\rho\widehat m_a-\E_\rho m_a\bigr|
\le\sqrt{\frac{\kappa_N(\rho,\delta)}{2N}}.
\]
Apply this argument first to $W_a=(U_a+B_U)/(2B_U)$ and then to $W_a=V_a/B_V$. A union bound gives, on a common event of probability at least $1-\delta$ and for every posterior,
\[
\E_\rho H_a\ge\widehat H(\rho)-B_U\sqrt{\frac{2\kappa_N(\rho,\delta)}{N}},
\qquad
\E_\rho D_a\le\widehat D(\rho)+B_V\sqrt{\frac{\kappa_N(\rho,\delta)}{2N}}.
\]
Substituting these inequalities into the definition of $\Gamma(\rho)$ proves \eqref{eq:pacbayes_main}.

It remains to justify the posterior-averaged predictor statement. Assume each candidate correction $h_a$ has a simultaneous validity lower bound
\[
\Risk(t)-\Risk(h_a)\ge H_a-2\beta_a\sqrt{D_a}.
\]
Let $h_\rho=\E_\rho h_a$. By convexity of squared risk, averaging predictors cannot increase risk beyond the posterior average of their risks:
\[
\Risk(h_\rho)=\norm{\E_\rho h_a-f^\star}^2
\le \E_\rho\norm{h_a-f^\star}^2
=\E_\rho\Risk(h_a).
\]
Therefore
\[
\Risk(t)-\Risk(h_\rho)
\ge
\E_\rho[\Risk(t)-\Risk(h_a)]
\ge
\E_\rho H_a-2\E_\rho[\beta_a\sqrt{D_a}].
\]
With a uniform validity budget, Jensen's inequality gives $\E_\rho[\beta_a\sqrt{D_a}]\le\beta_{\max}\sqrt{\E_\rho D_a}$, so $\Risk(t)-\Risk(h_\rho)\ge\Gamma(\rho)$.

\section{Preference-cycle lower bound}\label{app:hodge}
Let $G=(V,E,\omega)$ be a weighted comparison graph and let $r\in\R^E$ be an antisymmetric logit flow, with weighted inner product $\ip{a}{b}_\omega=\sum_{e\in E}\omega_ea_eb_e$. Let $d:\R^V\to\R^E$ be the graph-gradient map, $(du)_{ij}=u_i-u_j$, let $\mathcal G=\range(d)$ be the subspace of utility-consistent flows, let $P_\nabla$ be the orthogonal projection onto $\mathcal G$, and let $Q_\nabla=I-P_\nabla$ be the cyclic projection. If the target flow is utility-based, $r^\star\in\mathcal G$, then
\begin{equation}\label{eq:hodge_in_main}
\norm{r-r^\star}_\omega^2-\norm{P_\nabla r-r^\star}_\omega^2
=
\norm{Q_\nabla r}_\omega^2 .
\end{equation}
If the target is only approximately utility-based, $\norm{Q_\nabla r^\star}_\omega\le \beta$, the same calculation gives
\[
\norm{r-r^\star}_\omega^2-\norm{P_\nabla r-r^\star}_\omega^2
\ge
\norm{Q_\nabla r}_\omega^2-2\beta\norm{Q_\nabla r}_\omega .
\]
Thus weak-judge cycle energy yields a label-free lower bound only when target cyclic energy is independently bounded.

The exact-validity identity follows directly from orthogonal projection. Because $P_\nabla$ is the orthogonal projection onto $\mathcal G$ and $Q_\nabla=I-P_\nabla$, one has
\[
r-r^\star=(P_\nabla r-r^\star)+Q_\nabla r
\]
whenever $r^\star\in\mathcal G$, with the two terms orthogonal. Pythagoras gives
\[
\norm{r-r^\star}_\omega^2=\norm{P_\nabla r-r^\star}_\omega^2+\norm{Q_\nabla r}_\omega^2,
\]
which proves \eqref{eq:hodge_in_main}. If $\norm{Q_\nabla r^\star}_\omega\le\beta$, then
\[
r-r^\star=(P_\nabla r-P_\nabla r^\star)+(Q_\nabla r-Q_\nabla r^\star),
\]
and projection removes $Q_\nabla r$ but not $Q_\nabla r^\star$. Expanding squared risks gives
\[
\norm{r-r^\star}_\omega^2-\norm{P_\nabla r-r^\star}_\omega^2
=\norm{Q_\nabla r}_\omega^2-2\ip{Q_\nabla r}{Q_\nabla r^\star}_\omega
\ge\norm{Q_\nabla r}_\omega^2-2\beta\norm{Q_\nabla r}_\omega.
\]
For logistic transfer, assume that every coordinate of $r$ and $r^\star$ lies in $[-b,b]$; smoothness holds on all of $\R$ because $\ell_e''\le1/4$. Let $\sigma(z)=(1+e^{-z})^{-1}$, let $p_e=\sigma(r^\star_e)$, define $\ell_e(a_e)=-p_e\log\sigma(a_e)-(1-p_e)\log(1-\sigma(a_e))$, and set $\Phi(a)=\sum_{e\in E}\omega_e\ell_e(a_e)$. Let $m_b=\min_{|z|\le b}\sigma(z)(1-\sigma(z))$. Since $\ell_e''(z)=\sigma(z)(1-\sigma(z))$, $\ell_e$ is $m_b$-strongly convex and $1/4$-smooth on $[-b,b]$. Applying strong convexity around $r^\star$ to $r$ and smoothness around $r^\star$ to $P_\nabla r$, summing with weights, and using the approximate-cycle inequality gives
\[
\Phi(r)-\Phi(P_\nabla r)
\ge \frac{m_b}{2}\bigl(\norm{Q_\nabla r}_\omega^2-2\beta\norm{Q_\nabla r}_\omega\bigr)
-\left(\frac18-\frac{m_b}{2}\right)\bigl(\norm{P_\nabla r-P_\nabla r^\star}_\omega^2+\beta^2\bigr).
\]
This is a sufficient condition, not a necessary one; it is conservative because DPO-style objectives are nonlinear and projection identities for squared risk do not automatically imply logistic-risk improvement.

\section{Additional experimental details}\label{app:expdetails}
\paragraph{Controlled graph-signal regression.} The synthetic experiment uses the normalized Laplacian of a paired-copy cycle graph with $m=1024$ nodes and its first $128$ nonconstant eigenvectors. Paired copies are joined by edges of weight $1$, and each copy forms a cycle with edges of weight $0.15$. Markov smoothers use the lazy operator $T=I-\Lambda/2$, whose spectrum lies in $[0,1]$ because the normalized Laplacian has eigenvalues in $[0,2]$. Target coefficients are Gaussian, weighted by $(\lambda_j+10^{-3})^{-5/8}$, and scaled so that $\norm{\Lambda^{1/2}f_\beta}=\beta$; at $\beta=0$ the target is therefore zero, and every averaging operator, including the pair-averaging control, is valid there. The teacher error $b$ has Gaussian coefficients weighted by $(\lambda_j+10^{-3})^{3/8}$ and $\norm{b}=1$. The invalid control averages the teacher signal with its values at a uniformly random permutation of the nodes, projects the result back onto the retained modes, and is scored with the same graph budget. Because this projection depends on the eigenvector basis chosen within repeated eigenvalues, the control's entries are not bit-reproducible across numerical libraries. The experiment uses twenty seeds starting at $20260504$, validity budgets $\beta\in\{0,0.05,0.1,0.2,0.4,0.8\}$, and weak-label noise $\sigma=0.1$, which affects only the noisy weak labels used by the cross-validated smoother. The candidate family is fixed in advance: raw labels, Markov smoothers with depths $1,2,4,$ and $8$, hard projection, the minimax resolvent smoother, weak-label cross-validated graph smoothing, and an invalid pair-averaging control. Finite-sample selection uses label-free sample sizes $N\in\{16,32,64,128,256,512\}$ with $400$ repetitions per graph instance, comparing unadjusted-inconsistency selection with VAC selection. The best candidate is the one with the largest true gain among the Markov smoothers, hard projection, the resolvent, and the invalid control. At each $N$, each candidate's score is perturbed by Gaussian noise with standard deviation $s_a/\sqrt N$, where $s_a^2=D_a+\max(H_a,0)^2+1$; VAC uses $\Gamma_a$ plus this noise minus $1.64\,s_a/\sqrt N$, a per-candidate margin rather than the simultaneous bound of \Cref{thm:selection}, and unadjusted selection uses the inconsistency $C_k$, or $\max(H_a,0)$ for non-Markov candidates, plus the same noise. Panel B of \Cref{tab:synthetic_results} averages over $\beta>0$ because the control is valid at $\beta=0$; \Cref{tab:synthetic_selection_appendix} reports per-budget frequencies and the average over all budgets. At $\beta=0$, hard projection and the resolvent coincide and ties are assigned to hard projection, which understates VAC's best-selection frequency there. For this reason, the invalid-control entries of \Cref{tab:synthetic_results} can differ slightly across numerical libraries (for example, $0.716$ versus $0.711$ at $\beta=0$). Throughout, the simulation does not draw bounded label-free queries or apply the Hoeffding construction of \Cref{app:selection}. Ground truth is used only to report true risk reduction relative to the raw teacher. Two additional ablations evaluate the minimax interpretation. First, when the teacher is already consistent, the resolvent gain is $0.000\pm0.000$ at $\beta=0.2$. Second, a separate misspecification sweep at true budget $\beta^\star=0.2$ holds the target, teacher, and Laplacian fixed and varies only the budget $\widehat\beta$ used to construct the resolvent correction. Severe underestimation is harmful: treating the constraint as exact, $\widehat\beta=0$, causes excessive smoothing with gain $-11.579\pm2.774$, and $\widehat\beta=0.5\beta^\star$ still gives a negative mean gain of $-0.035$. Milder underestimation can help on average, for example $0.467$ at $\widehat\beta=0.75\beta^\star$, because the resolvent is minimax rather than optimal for the average target. The correctly specified budget yields $0.449\pm0.056$. Overestimation is conservative rather than harmful: $\widehat\beta=1.25\beta^\star$ still yields a positive mean gain of $0.199$, and once $\widehat\beta\ge\norm{\Lambda^{1/2}t}$ the correction reduces to the identity with gain $0.000\pm0.000$, as predicted by \Cref{thm:sharp_minimax}. The sweep was run separately from \Cref{tab:synthetic_results}, so its $\widehat\beta=0$ and $\widehat\beta=\beta^\star$ values need not coincide exactly with the hard-projection and resolvent entries in the $\beta=0.2$ row of that table.

Within each seed, every method receives the same graph, target $f_\beta$, and teacher $t=f_\beta+b$. The construction makes the hard-projection failure measurable: the teacher error is normalized, $\norm{b}^2=1$; the target satisfies $\norm{\Lambda^{1/2}f_\beta}=\beta$; and both signals lie in nonconstant graph modes, so hard projection onto $\ker(\Lambda)$ returns zero. Consequently,
\[
\Risk(t)-\Risk(h_{\rm HP})=1-\norm{f_\beta}^2 .
\]
At $\beta=0$ this equals one. As $\beta$ increases, projection deletes genuine target variation, and because the construction emphasizes low-eigenvalue modes, even a small Laplacian budget permits a large ordinary squared norm $\norm{f_\beta}^2$; this produces entries such as $-11.777$ at $\beta=0.2$. The construction is designed to exhibit this failure regime under controlled validity, not to suggest that projection generally performs this badly on real data.

\begin{table}[H]
\centering
\caption{Synthetic selection frequencies by validity budget at $N=128$ and $N=512$ (left), and averaged over all budgets including $\beta=0$ (right).}
\label{tab:synthetic_selection_appendix}
\scriptsize
\setlength{\tabcolsep}{2.0pt}
\renewcommand{\arraystretch}{1.05}
\begin{minipage}[t]{0.56\linewidth}\centering
\begin{tabular}{@{}llcccc@{}}
\toprule
$N$ & $\beta$ & Unadj. best & VAC best & Unadj. inv. & VAC inv.\\
\midrule
128 & 0.0 & 0.372 & 0.154 & 0.224 & 0.146\\
128 & 0.05 & 0.203 & 0.320 & 0.328 & 0.008\\
128 & 0.1 & 0.164 & 0.259 & 0.346 & 0.000\\
128 & 0.2 & 0.085 & 0.176 & 0.391 & 0.000\\
128 & 0.4 & 0.015 & 0.133 & 0.389 & 0.000\\
128 & 0.8 & 0.000 & 0.103 & 0.324 & 0.000\\
512 & 0.0 & 0.408 & 0.270 & 0.165 & 0.215\\
512 & 0.05 & 0.183 & 0.685 & 0.331 & 0.001\\
512 & 0.1 & 0.091 & 0.516 & 0.371 & 0.000\\
512 & 0.2 & 0.022 & 0.295 & 0.383 & 0.000\\
512 & 0.4 & 0.000 & 0.153 & 0.316 & 0.000\\
512 & 0.8 & 0.000 & 0.097 & 0.176 & 0.000\\
\bottomrule
\end{tabular}
\end{minipage}\hfill
\begin{minipage}[t]{0.42\linewidth}\centering
\begin{tabular}{@{}lcccc@{}}
\toprule
$N$ & Unadj. best & VAC best & Unadj. inv. & VAC inv.\\
\midrule
16 & 0.149 & 0.110 & 0.341 & 0.020\\
32 & 0.151 & 0.125 & 0.345 & 0.021\\
64 & 0.148 & 0.153 & 0.336 & 0.023\\
128 & 0.140 & 0.191 & 0.333 & 0.026\\
256 & 0.130 & 0.255 & 0.317 & 0.032\\
512 & 0.117 & 0.336 & 0.290 & 0.036\\
\bottomrule
\end{tabular}
\end{minipage}
\end{table}

The scripts write the outputs required for reproducibility to disk: synthetic oracle, selection, and ablation CSV files with JSON summaries, and, for CIFAR, per-seed audit, candidate, and selection records.

\section{Certified CIFAR-10 experiment details}\label{app:cifar_cert}
\paragraph{Data, teachers, and splits.} For each seed $20260504$ through $20260513$, $500$ labeled images per class train the weak teacher, $100$ images per class are held out and not used, and the remaining $8{,}800$ cat and dog training images form the weak-labeled pool, split into $2{,}200$ scoring images and a disjoint $6{,}600$-image training pool. Teacher A is a four-layer ConvNet trained for $100$ epochs by SGD with momentum $0.9$, weight decay $5\times10^{-4}$, cosine learning-rate decay from $0.05$, random crop, and horizontal flip. Teacher B uses the same images, architecture, and optimizer without augmentation. Squared risk is computed for the scalar output $t(x)=\Pr(\text{dog}\mid x)$ against $f^\star(x)\in\{0,1\}$.

\paragraph{Exact flip constraint.} Under the flip-symmetrized law, $C_1(t)=\E[(t(X)-t(FX))^2]/4$, and the per-image statistic lies in $[0,1/4]$. The certificate is the one-sided empirical-Bernstein lower bound of \citet{maurer2009empirical} at $\delta=0.05$, computed on the scoring images; a Hoeffding bound with the same range gives $0.0009\pm0.0007$ for teacher A (positive in nine seeds) and $0.0512\pm0.0027$ for teacher B. Because the target is flip-invariant, the realized gain on any labeled set equals its label-free inconsistency exactly, so the test set checks only concentration: the certificate lies below the test-set inconsistency in every seed. The certificate concerns the flip-symmetrized law; horizontally flipped CIFAR images are themselves natural images, so this law is close to the natural one, but we do not bound the difference.

\paragraph{Graph constraints.} Features are the pooled outputs of DINOv2-small \citep{oquab2024dinov2} and the average-pooled features of ImageNet-pretrained ResNet-18 \citep{he2016deep}, both on images upsampled to $224$ pixels, and normalized raw pixels; none uses CIFAR labels or the weak teacher. Each graph is the union of directed $\ell$-nearest-neighbor relations under cosine similarity; the random graph joins each node to $10$ uniformly chosen nodes. With degrees $d_i$, the Metropolis--Hastings kernel \citep{hastings1970monte} is $K_a(i,j)=\min\{1/d_i,1/d_j\}$ for neighbors, with the remaining mass on $i$. It is symmetric and hence reversible for the uniform law on the pool, and its lazy version gives $\Lambda_a=(I-K_a)/2$ and $\norm{\Lambda_a^{1/2}f^\star}^2=q_a/4$, where $q_a$ is the probability that one step of $K_a$ changes the class. The audit draws $200$ start nodes, shared across graphs, takes one step of each kernel, and bounds $q_a$ by one-sided Clopper--Pearson limits \citep{clopper1934use} with a Bonferroni correction over the five graphs at $\delta=0.05$. It uses $857$--$918$ gold labels per seed, and its simultaneous event holds in nine of ten seeds; in the remaining seed, only the pixel graph exceeds its bound, and VAC selects a DINOv2 graph whose bound holds. The audit estimates of the class-change rates are $0.072$ and $0.073$ for the DINOv2 graphs, $0.17$ for the ImageNet graph, $0.28$ for the pixel graph, and $0.46$ for the random graph; the true pool rates, computed from all gold labels, are $0.061$, $0.069$, $0.165$, $0.298$, and $0.456$. Since $D_{\rm train}$ is finite, all eigendecompositions and the scores $H_a$ and $D_a$ are exact. For each graph, the candidates are $T_a^k$ with $k\in\{1,2,4,8,16\}$ and the resolvent of \Cref{thm:sharp_minimax} at the audited budget; the identity, with score zero, is always available. The selected DINOv2 graph is the $\ell=5$ graph in five seeds and the $\ell=10$ graph in five seeds, for both teachers.

\paragraph{Pilot.} The candidate family was chosen from a pilot with split seed $20260503$, which is not among the reported seeds. The pilot re-samples the same cat and dog training images, so its pool overlaps each reported pool. It used gold labels to compare candidate graphs and teachers and found that DINOv2 graphs admit a positive certificate for teacher A, whereas ImageNet graphs do not. The reported budgets come from fresh audits whose sampling is independent of this choice, so each certificate remains valid on its audit event; the overlap affects only how the candidate family was chosen. Repeating the pilot on the $2{,}000$ cat and dog test images, which belong to no reported pool, gives the same choice: with true budgets, the DINOv2 graphs admit positive certificates for teacher A ($0.008$--$0.010$), whereas the ImageNet graph does not.

\paragraph{ImageNet-feature graphs alone.} An earlier run, with its protocol written in advance, used only the ImageNet, pixel, and random graphs with teacher A. VAC selected the identity in all ten seeds. The abstention was not caused by the audit: on the ImageNet $\ell=10$ nearest-neighbor graph, the true budget computed from all gold labels averages $0.203$, while the teacher's variation along the graph is $\norm{\Lambda^{1/2}t}=0.200$, and the true budget exceeds it in seven of ten seeds. By \Cref{thm:sharp_minimax}, no correction then has positive worst-case gain. The realized gains were nevertheless large, with $T^4$ on this graph reducing risk by $0.062\pm0.007$, which shows that a worst-case certificate can miss large practical gains when the target varies along the constraint almost as much as the teacher.

\paragraph{Sources of conservatism.} \Cref{tab:cifar_decomp} recomputes the resolvent on the DINOv2 $\ell=5$ graph for teacher A with the true budget in place of the audited one. This analysis uses gold labels for the budget and is not a certificate. The audited budget exceeds the true budget by about $40\%$ on average ($0.176$ versus $0.123$). Because the budget enters the resolvent, this slack weakens the correction as well as the certificate: with the true budget, the realized gain rises from $0.018$ to $0.055$ and the certificate from $0.002$ to $0.014$. Even at the true budget, the certificate is about a quarter of the realized gain, reflecting the least-favorable target in the validity class. Finally, full smoothing realizes $0.087$, more than the minimax correction at the true budget, because the actual labels are smoother along the graph than the worst case allows. With the audited budget, this graph gives the identity in two seeds, in which VAC selects the $\ell=10$ graph instead.

\begin{table}[H]
\centering
\caption{Sources of conservatism for teacher A on the DINOv2 $\ell=5$ graph over ten seeds (mean $\pm$ standard deviation). True-budget rows use gold labels and are not certificates.}
\label{tab:cifar_decomp}
\footnotesize
\setlength{\tabcolsep}{3.0pt}
\renewcommand{\arraystretch}{1.08}
\begin{tabular*}{\linewidth}{@{\extracolsep{\fill}}lccc@{}}
\toprule
Correction & Budget & Certified gain & Realized gain\\
\midrule
Resolvent, audited budget & $0.176\pm0.020$ & $0.0016\pm0.0012$ & $0.0181\pm0.0108$\\
Resolvent, true budget & $0.123\pm0.001$ & $0.0135\pm0.0022$ & $0.0548\pm0.0058$\\
Full smoothing $T^{16}$ & -- & -- & $0.0869\pm0.0070$\\
\bottomrule
\end{tabular*}
\end{table}

\paragraph{Caveats.} The audit uses nearly as many gold labels as the teacher, and DINOv2 is a much stronger model than the weak teacher, so the constraint, like a paraphrase generator in language tasks, carries information beyond the weak teacher. The experiment certifies corrected labels; it does not certify a trained student.

\section{ARC experiment details}\label{app:arc}
\paragraph{Data and weak teacher.} We use the Easy and Challenge subsets of ARC \citep{clark2018arc} (dataset revision \texttt{210d026}) with their official splits: $3{,}370$ training questions ($2{,}251$ Easy, $1{,}119$ Challenge), $869$ validation questions, and $3{,}548$ test questions ($2{,}376$ Easy, $1{,}172$ Challenge). The weak teacher, Qwen3-1.7B with thinking disabled, receives the question and labeled options and is asked to reply with one label; its probabilities are the softmax of the next-token logits restricted to the displayed labels. Each question is scored under every option order ($n!$ orders for $n$ options) and each of three label styles, and every prediction is mapped back to canonical option identities. Before scoring, an audit scans every question and option for position-referential wording, such as references to a lettered or ordinal option. It flagged two candidates, both cleared on manual review, so no question was excluded.

\paragraph{Constraints, budgets, and scores.} The law $P$ is uniform over questions of a split and, given a question, uniform over its views. Rotating the displayed order, permuting it, and changing the label style are group actions on the views, so averaging over an orbit is a $P$-self-adjoint projection and the target, which does not depend on the view, is exactly invariant. The invalid control averages, at a fixed view, over all questions of the split with the same number of options; it changes the target, and its budget follows from $\norm{(I-T)f^\star}^2\le\norm{f^\star}^2=1$. For each rule, the per-question statistic $z_a(q)$, the mean over views of $\norm{t-T_at}^2$, lies in $[0,2]$; the score is the Maurer--Pontil lower bound on its mean minus $2\beta_a$ times the square root of the corresponding upper bound, each at level $0.05/10$. VAC selects the highest score, or the identity if no score is positive, and the raw-inconsistency rule selects the largest mean $z_a$. Since $T_a$ is a projection, the realized gain under $P$ equals $H_a$ exactly for the valid rules, which the test-set column of \Cref{tab:arc_vac} confirms.

\paragraph{Students.} Each student sees the questions in their original order and label style, with the corrected label of that view as a soft target. The student, Qwen3-4B, is fine-tuned with LoRA (rank $16$, scaling $32$, dropout $0.05$) for $3$ epochs by soft-target cross-entropy over the answer-label logits, with learning rate $2\times10^{-4}$, weight decay $0.01$, $5\%$ warmup, effective batch size $32$, and maximum length $512$. Each method is trained with seeds $20260728$ through $20260732$, and the teacher labels are fixed across seeds. Intervals are paired $t$ intervals over the five seeds and reflect student-training randomness only.

\paragraph{Pre-registration.} The views, candidate rules, budgets, scoring rule, and three success criteria (a positive certificate that holds on test, a raw-inconsistency pick with negative realized gain, and a VAC student at least as accurate as Raw W2S) were committed to version control before the teacher was queried. All three criteria hold.

\paragraph{Earlier fixed-order run.} An earlier experiment scored the teacher under all six orders for three-option questions and eight fixed orders for four- and five-option questions, and trained students on the average without a selection step. Those orders are neither a group nor closed under inversion, so the average is not a reversible kernel and that run is not a certified instance of \Cref{thm:markov}. \Cref{tab:arc_absolute} reports it. Its permutation-averaged student matches the VAC student of \Cref{tab:arc_results}; the single-permutation arm isolates averaging from using another valid view, and the invalid control there replaces one option's content by an option from another question.

\begin{table}[H]
\centering
\caption{Earlier fixed-order ARC run on the combined test set ($3{,}548$ questions). Label columns are computed on the test questions; on the training split, raw and permutation-averaged label accuracies are $0.843$ and $0.869$. Student entries are mean $\pm$ standard deviation over five training seeds.}
\label{tab:arc_absolute}
\footnotesize
\setlength{\tabcolsep}{3.0pt}
\renewcommand{\arraystretch}{1.08}
\begin{tabular*}{\linewidth}{@{\extracolsep{\fill}}lcccc@{}}
\toprule
Pseudo-label & Label accuracy & Label Brier & Student accuracy & Student Brier\\
\midrule
Raw W2S (weak teacher) & $0.833$ & $0.314$ & $0.897\pm0.003$ & $0.156\pm0.004$\\
Permutation average & $0.862$ & $0.205$ & $0.913\pm0.002$ & $0.125\pm0.002$\\
Single permutation & $0.838$ & $0.311$ & $0.899\pm0.004$ & $0.149\pm0.005$\\
Invalid control & $0.799$ & $0.358$ & $0.894\pm0.003$ & $0.166\pm0.003$\\
\bottomrule
\end{tabular*}
\end{table}

In that run, permutation averaging adds $1.61$ points over Raw W2S ($[1.28,1.94]$) and $1.47$ over the single permutation ($[0.84,2.09]$); the single permutation changes accuracy by $+0.14$ points ($[-0.41,0.69]$), and the invalid control by $-0.33$ ($[-0.54,-0.12]$). Its Raw W2S students are $0.3$ points more accurate than those of \Cref{tab:arc_results}, which were trained on different hardware.

\section{Approximately valid constraints on language models}\label{app:llm_approx}
Each of the following studies was pre-registered in the same way as the ARC run, and we report all of them.

\paragraph{Rephrasing on ARC.} The weak teacher rewrites each question stem once (temperature $0.7$), and the constraint pairs each question with its rewrite, alone or combined with the order and style views. A Qwen3-14B judge, which sees the original question, the rewrite, the options, and the gold option but no teacher output, marks $44$ of the $869$ validation rewrites as changing the answer, so the budget is $\bar\beta=\sqrt{\bar q/2}=0.18$ with $\bar q=0.065$ the one-sided $95\%$ Clopper--Pearson bound. The teacher's inconsistency under rephrasing is small ($0.057$, and $0.023$ on top of the order and style views, whose square root is below $\bar\beta$), so the resolvent keeps most of the original label, and VAC keeps the order-and-style rule and abstains on rephrasing. Full averaging over the rewrites realized slightly more ($0.124$ versus $0.122$ at the original view on test), so the predicted advantage of partial averaging did not appear. Students trained with full averaging over the rewrites reach $0.912\pm0.002$ accuracy, against $0.913\pm0.001$ for VAC (difference $+0.11$ points, $[-0.05,0.28]$), and VAC's Brier is lower by $0.004$ ($[0.002,0.006]$).

\paragraph{Translations on Global-MMLU.} On $6{,}000$ MMLU items from Global-MMLU \citep{singh2024globalmmlu} in English, five high-resource languages, and three low-resource languages, the constraint averages the teacher over translations of the same item, weighted by a law that gives English probability $0.5$. The teacher's accuracy is $0.53$ in English, $0.41$--$0.51$ in the high-resource languages, and $0.28$--$0.31$ in the low-resource ones. A Qwen3-14B judge flags $6$--$11\%$ of translations as possibly changing the keyed answer, giving budgets $0.21$ and $0.29$. VAC selects the resolvent over all languages (certified $0.049$, realized $0.220$). Full averaging realized more ($0.305$), but its certificate is negative, and the comparison is biased toward it, because broken translations are scored against the English key, under which the target is exactly invariant. Qwen3-4B students show no accuracy gain over Raw W2S ($-0.3$ points for VAC, $-0.7$ for full averaging, both intervals containing zero), although both reduce squared error. Full averaging lowers English accuracy by $2.8$ points ($[1.2,4.4]$), which VAC avoids (VAC minus full averaging in English: $+1.9$ points, $[0.9,3.0]$).

\paragraph{Text-similarity graphs on AG News.} On AG News business versus science and technology, a pilot on a split disjoint from all reported data compared TF-IDF and MiniLM nearest-neighbor graphs for zero-shot Qwen3-1.7B and Qwen3-0.6B teachers. Along every graph, the teacher's variation was about equal to that of the true labels (both $0.13$--$0.23$), so even the true budget admits a certified gain of at most $0.0005$, and VAC abstains. A few-shot teacher with randomly drawn examples varied more, but certifying it would have needed about $2{,}300$ audit labels for $4{,}000$ articles. The zero-shot teacher's errors are shared by similar articles, so the graph does not expose them. One smoothing step still realized a gain of about $0.04$, and full averaging collapsed the labels. We did not run the pre-registered study.

\paragraph{Summary.} With approximately valid constraints, VAC was safe in all three studies, but none showed a clear student gain or the predicted advantage of partial over full averaging. A test of that regime needs a constraint along which the target really changes, with gold labels for the changed inputs.

\section{Additional related work}\label{app:related}
\paragraph{Consistency regularization and augmentation invariance.} Consistency has long been used as a regularizer in semi-supervised learning. Temporal ensembling and Mean Teacher encourage predictions to remain stable across stochastic perturbations or training trajectories \citep{laine2017temporal,tarvainen2017mean}; virtual adversarial training enforces local smoothness around inputs \citep{miyato2019virtual}; MixMatch and FixMatch combine augmentation consistency with pseudo-labeling and confidence thresholding \citep{berthelot2019mixmatch,sohn2020fixmatch}. Group-theoretic data augmentation similarly views valid transformations as label-preserving orbits \citep{chen2020group}. The present analysis differs from consistency regularization: under exact validity, weak-teacher trajectory inconsistency equals a squared-risk reduction from smoothing, whereas under approximate validity the same quantity is reduced by a validity-budget penalty. Thus consistency defines a label-free lower bound and supplies the input to a minimax correction problem.

\paragraph{Graph smoothing, inverse problems, and preference consistency.} Graph-based semi-supervised learning and manifold regularization use Laplacian smoothness to propagate labels over data graphs \citep{zhu2003semi,zhou2004learning,belkin2006manifold}. Classical inverse-problem theory studies spectral filters and Tikhonov regularization \citep{engl1996regularization}. These tools are mathematically close to the Markov and resolvent operators studied here, but their usual role is to regularize supervised or semi-supervised estimators rather than to lower-bound weak-label error from label-free queries. In preference learning, HodgeRank decomposes pairwise comparisons into globally ranked and cyclic components \citep{jiang2011hodge}, while RLHF and DPO use pairwise preferences to align language models \citep{ouyang2022training,rafailov2023dpo}. This decomposition provides the orthogonal structure needed to analyze cyclic weak-preference components under an explicit approximate-utility validity assumption.

\end{document}